\documentclass[lettersize,journal]{IEEEtran}
\usepackage{amsmath,amsfonts}
\usepackage{algorithmic}
\usepackage{algorithm}
\usepackage{array}
\usepackage[caption=false,font=normalsize,labelfont=sf,textfont=sf]{subfig}
\usepackage{textcomp}
\usepackage{stfloats}
\usepackage{url}
\usepackage{verbatim}
\usepackage{graphicx}
\usepackage{cite}
\usepackage{amssymb}  
\usepackage{booktabs}
\usepackage{soul}
\usepackage[normalem]{ulem}

\usepackage[pdftex,dvipsnames,table]{xcolor}
\usepackage{multirow}

\usepackage{hyperref}
\usepackage{tikz}
\usepackage{orcidlink}

\usepackage{todonotes}

\begin{document}

\title{DistribINR: Multi-scale Distribution Modeling Through Implicit Neural Representation}

\author{Zhimin Li$^{1}$\,\orcidlink{0000-0003-4324-741X},
Timbwaoga A. J. Ouermi$^{1}$\,\orcidlink{0000-0002-3406-899X},
Alper Sahistan$^{2}$\,\orcidlink{0000-0002-3480-7713},
Tushar M. Athawale$^{1}$\,\orcidlink{0000-0003-3163-6274},
David R. Pugmire$^{1}$\,\orcidlink{0000-0003-0647-2634},
Kenneth Moreland$^{1}$\,\orcidlink{0000-0002-7051-3288},
and Joshua A. Levine$^{2}$\,\orcidlink{0000-0002-4302-1704}\\[2pt]
{\small  $^{1}$Oak Ridge National Laboratory, USA\quad$^{2}$Scientific Computing and Imaging Institute, University of Utah, USA}}


\markboth{Journal of \LaTeX\ Class Files,~Vol.~14, No.~8, August~2021}%
{Shell \MakeLowercase{\textit{et al.}}: A Sample Article Using IEEEtran.cls for IEEE Journals}


\maketitle

\begin{abstract}
Implicit neural representations (INRs) are becoming an effective way of compactly representing large-scale scientific volume data. 
However, scientific analysis and visualization often ask where values or features of interest occur, yet point-wise INRs cannot summarize a region directly, requiring the reconstruction of the whole scientific data to identify the regions worth examining and incurring substantial computational overhead.
To address this limitation, we introduce a distribution modeling framework, {\em DistribINR}, that enables an INR to query both point-wise values and value distributions of spatial blocks from arbitrary regions by demanding.
The spatial region distribution prediction not only provides a statistics summary about a spatial region but also guides efficient data queries and feature search, which substantially reduces the number of inference queries for regions of interest.
We characterize the challenges and properties of regional distribution modeling and demonstrate the usability of our approach through a range of use cases including value range query (1560.9x), adaptive volume reconstruction (20x), temporal adaptive refinement (4.3x), distribution-based feature tracking (207x) and reconstruction uncertainty estimation. 
Finally, we show the generalization of this technique to different INR architectures.
\end{abstract}


\section{Introduction}
Scientific experiments and simulations produce large-scale volumetric datasets at an unprecedented rate, which creates challenges for data storage, transmission, analysis, and visualization. 
Recently, implicit neural representations (INRs)~\cite{han2022coordnet,lu2021compressive} have emerged as a powerful paradigm for scientific data representation, offering a compact and continuous representation of complex scientific data. 
Instead of representing data on a dense grid, INRs encode 
scientific fields as a neural function which enables to query any arbitrary region 
by demanding.

Despite these advantages, INRs are primarily designed for point-wise queries: given a spatial coordinate, the network predicts the scalar value at that location. 
Many visualization and analysis tasks, however, require regions of interest rather than individual points.
For example, isosurface extraction~\cite{10.1145/37401.37422} requires determining whether a region contains a target isovalue; active feature detection and tracking~\cite{ozer2013activity,dutta2016tracking,wei2015efficient} requires identifying regions containing values or structures of interest.
With a traditional INR, answering such questions typically requires dense queries,  potentially reconstructing the entire volume even when the region of interest is relatively small.

Recent approaches use neural network range analysis~\cite{li2024improving,sharp2022spelunking} to estimate the minimum and maximum values within a spatial region.
Such analysis is often limited by the accuracy of range analysis when periodic activation functions~\cite{sitzmann2020implicit} or feature encoding layers~\cite{tancik2020fourier} are used. 
Also, range analysis currently only supports a limited set of architectures and how it applies to broader architectures such as WIRE~\cite{saragadam2023wire} or FINER ~\cite{liu2024finer} remains under explore.
Furthermore, value range information help spatial pruning, but it obscures the distribution of values within the range, which is often required in many visualization algorithms~\cite{thompson2011analysis,wang2017statistical}, limiting analysis capabilities. 

In this work, we build on a new INR formulation by asking not only \emph{``what is the value at this point?''} but also \emph{``what is the value distribution in this region?''}. 
In particular, we introduce a multi-scale distribution modeling framework, {\em DistribINR}, in which an INR can query the value distribution of a spatial block or a voxel value at arbitrary region, as demonstrated in Figure~\ref{fig:tree_block_distribution_prediction}. 
At the coarse scale, the model predicts the distribution of voxel values within a region.
At the finest scale, where the block contains a single voxel, the distribution degenerates to a point value.



Learning such a data representation introduces several challenges. The value distribution within a spatial block may be complex and multimodal, making it difficult to model without restrictive parametric assumptions, such as Gaussianity~\cite{chen2025explorable}. Spatial blocks also vary in location and scale, resulting in a large number of distributions to represent. This raises the question of how to train a model to capture them all and how to represent both block-level distributions and pixel-level signals in a single compact neural network.
To address the above challenges, we utilize the distribution prediction INR~\cite{li2026errorawaredistributionprediction} as a backbone which predicts the non-parameter distribution histogram. 
Our study finds that such an DistribINR  can not only predict distribution of selected target blocks but also generalize the block distribution prediction across spatial and scale axis using limited amount of block distribution during training. 
Our design uses a hierarchical sampling strategy to model distribution across multiple spatial scales. 
The model training under such a design can not only to query the block distribution properly but also provide high quality data reconstruction.

In this paper, we demonstrate our representation can benefit a range of use cases including value range queries~\cite{chaudhuri2014efficient}, adaptive volume reconstruction~\cite{levoy1990volume}, selective reconstruction of time-varying volumes~\cite{ozer2013activity}, distribution-based feature tracking~\cite{dutta2016tracking}, and reconstruction uncertainty estimation\cite{li2026errorawaredistributionprediction}. 
At the end, we demonstrate that the framework can work across multiple INR architectures and is not restricted to a particular neural architecture. 
We summarize the contribution of this paper as follows:

\begin{itemize}
    \item A multi-scale distribution modeling approach for scientific volume data, which enables querying arbitrary block region's distribution and point-wise values, without prior distribution constraints (Sec. 4).
    \item A study reveals the challenge and properties of block-based distribution modeling, characterizing how block scale and sampling coverage affect the predicted distribution accuracy and generalization (Sec. 5).
    \item An evaluation demonstrates the versatility and computational efficiency of the proposed representation across a range of use cases. We further demonstrate its generalizability across different INR architectures and its ability to provide informative uncertainty estimates (Secs.~5 and~6) 
\end{itemize}
\section{Related Work}
The histogram-based distribution analysis and implicit neural representations for scientific data modeling are widely studied in the scientific visualization community. However, few work designed INR to predict distribution histogram and connect these two topics together. This section reviews relevant research in these areas.

\subsection{Distribution-based Scientific Data Visualization and Analysis}

Researchers have explored distribution-based techniques~\cite{wei2015efficient,4587654,1640835,wei2017distsearch,lu2015compact} in scientific visualization as an alternative to operating directly on individual scalar samples. 
By summarizing value collections within spatial regions, these approaches reduce data complexity while retaining statistical information useful for downstream visualization and analysis.  

Thompson et al. introduce Hixels~\cite{thompson2011analysis}, a histogram-based representation for large-scale scientific data that supports tasks such as fuzzy isosurface extraction and uncertainty-aware topological analysis.
Johnson and Huang~\cite{johnson2009distribution} proposed a distribution-driven approach to volume visualization that defines features based on local value distributions, rather than conventional scalar- or gradient-based properties. 
Block-based distributions are also used in time-varying data for feature tracking~\cite{gu2011transgraph} or for understanding isosurface statistics~\cite{hamish2006histograms}.
Spatially organized histograms have also been used to explore multivariate distributions and their spatial and temporal trends~\cite{Neuroth2017}.
Wang et al.~\cite{wang2017statistical} proposed a value-based spatial distribution that augments block-wise value distributions with Spatial GMMs to preserve spatial information that conventional histogram-based representations discard.
Lundström et al.~\cite{lundstrom2006local} leveraged local intensity histograms to incorporate spatial neighborhood information into transfer function design, enabling automatic tissue detection and improved visual discrimination.
Sicat et al.~\cite{sicat2014sparse} proposed Sparse PDF Volumes, which leverage voxel-neighborhood intensity distributions to preserve visual features across resolution levels.

\subsection{INR for Scientific Data Representation}
Implicit neural representations have been utilized as compaction schemes for large-scale scientific data. 
Lu et al.~\cite{lu2021compressive} demonstrate INR's ability to approximate scientific data and achieve a significant compression ratio; Han and Wang~\cite{han2022coordnet} apply this technique to time-series volumetric data and outperform previous state-of-the-art lossy compression~\cite{ballester2019tthresh}. Mohan et al.~\cite{Mohan2025DINR} propose to use INR as the primary data format by reconstructing the time-varying X-ray tomography directly as a space-time INR. A list~\cite{reiser2021kilonerf,saragadam2022miner,tang2023ecnr} of works follow this path to improve INR's compression performance and computational efficiency. Li et al.~\cite{li2026errorawaredistributionprediction} compare multiple training frameworks in a lightweight INR architecture to predict a distribution of a voxel's scale value and use it to quantify uncertainty. These methods mainly map an input coordinate to an output scale value or a distribution. Other uncertainty-aware INRs have been developed for scalar-field volume visualization~\cite{saklani2024uncertainty} and vector-field analysis~\cite{Kumar2025uncertainty-aware}.

Sharp and Jacobson~\cite{sharp2022spelunking} introduced a range-analysis-based framework for robust geometric queries on neural implicit surfaces, enabling efficient operations such as ray casting, closest-point queries, and collision detection. Interactive ray tracing of large volumetric INRs has been enabled via hash encoding~\cite{Wu2024IVVHash} and GPU caching~\cite{zavorotny2025cluster}.Sahistan et al.~\cite{Sahistan2026VizINR} enable interactive volume rendering of time-varying INRs by querying the original network directly, without caching and resampling.
Chen et al.~\cite{chen2025explorable} introduced Explorable INR, an implicit neural representation that employs probabilistic affine forms for uncertainty propagation and gradient-based optimization for parameter exploration, enabling statistical analysis and inverse parameter search without reconstructing full simulation fields.
Instead of predicting a single voxel's scale value or distribution, our design extends the distribution to a data block at a different scale at arbitrary regions, which enables more efficient statistical queries and analysis of scientific data.

\section{Implicit Neural Representation for Summary Statistic Modeling}

\begin{figure*}[hbt!]
\centering   
\includegraphics[width=\linewidth]{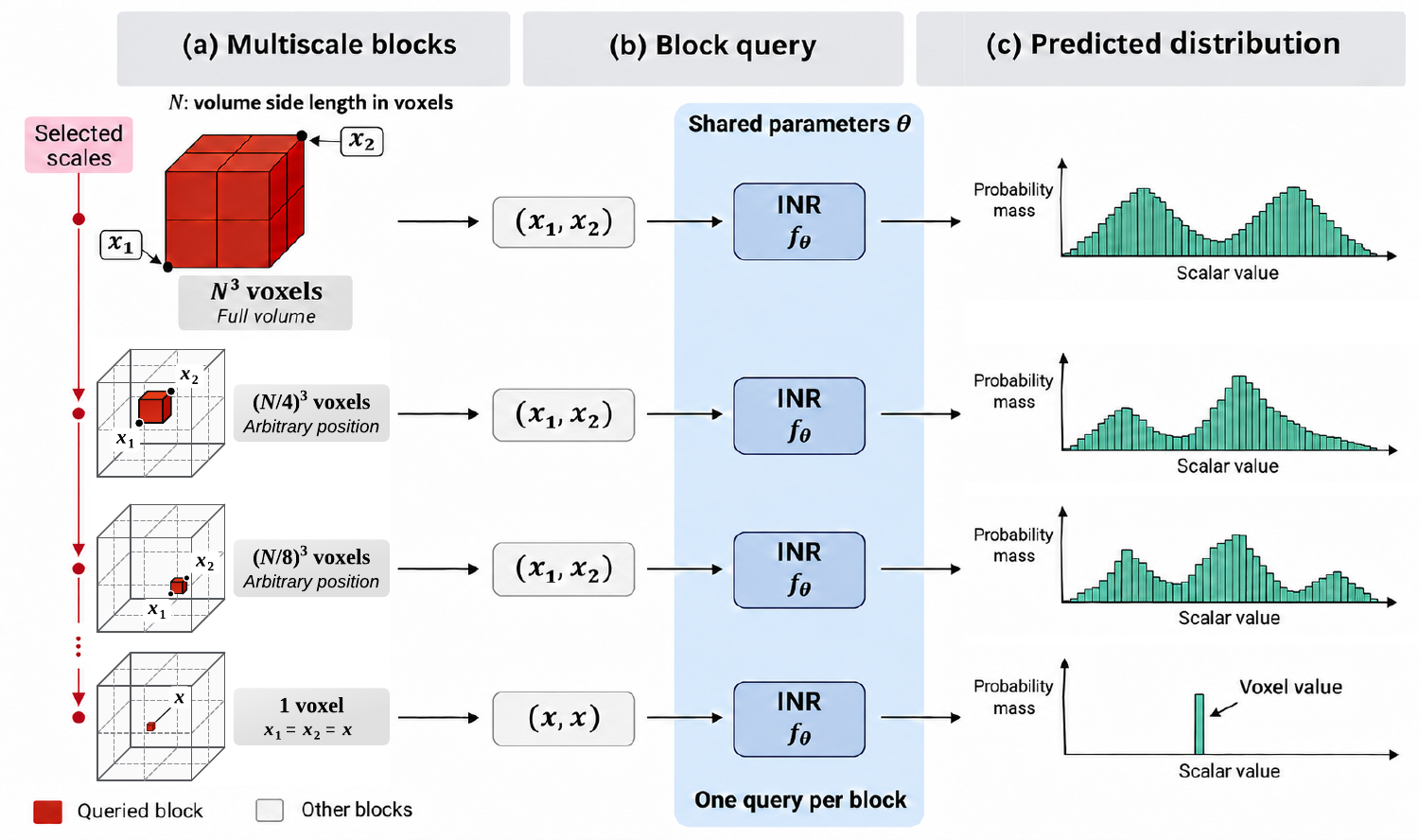}
\caption{Overview of the multiscale distribution modeling framework. (a) Spatial blocks of a volume with scales from the full \(N^3\) voxels to individual voxels. The queried blocks can locate at arbitrary position and highlighted in red. (b) Each block is specified by two opposite corners, \(\mathbf{x}_1\) and \(\mathbf{x}_2\), and queried independently through the same INR. (c) The INR predicts a histogram of scalar values within the queried block.
At the finest scale, \(\mathbf{x}_1=\mathbf{x}_2=\mathbf{x}\), and the target histogram concentrates all probability mass in the bin containing its value and the target distribution becomes a point mass at the voxel value. The overall model unifies regional block distribution queries with point-wise reconstruction.}
\label{fig:tree_block_distribution_prediction}
\end{figure*}

Implicit neural representations often perform point estimation by mapping an input coordinate $x$ to a scale value. 
In this work, we extend the point-wise formulation to model the value distribution of a spatial block. The overall modeling framework is shown in Figure~\ref{fig:tree_block_distribution_prediction}. 
Given a spatial block specified by its diagonal two locations $ x_1$ and $x_2$, the INR predicts a distribution p that summarizes the scalar values contained within the block. 
When $x_1$ is equal to $x_2$, the block is a single voxel, and its distribution is a delta function. 
The point-wise INR reconstruction can therefore be viewed as a special case of our distribution modeling framework. 
We use three approaches to capture the statistical information of a data block, which is value range, Gaussian, and no-parameter distributions:

\textbf{Range modeling} 
summarizes each block using its minimum and maximum scalar values. Given the ground-truth range ($v_{min}$, $v_{max}$), the network predicts ($v'_{min}$, $v'_{max}$) and minimizes the squared error between the predicted and ground-truth values.
The loss is defined in equation~\ref{eq:min_max_loss}. 
Instead of describing how values are distributed within the interval, it provides a compact estimation of the value that may occur inside a block. If $x_1$ equals $x_2$, which means the block is a voxel, the voxel value is $(v'_{min} + v'_{max})/2$

\begin{equation}\label{eq:min_max_loss}
\mathcal{L}_{\mathrm{range}} = (v'_{min}-v_{min})^2 + (v'_{max}-v_{max})^2
\end{equation}

\textbf{Gaussian modeling} approximates the value distribution within each block with a Gaussian.
Assume $q=\mathcal{N}(\mu,\sigma^2)$ is the block distribution and $p=\mathcal{N}(\hat{\mu},\hat{\sigma}^2)$ is the predicted Gaussian distribution.
We use the Kullback-Leibler (KL) divergence loss of the two Gaussian distributions to optimize the training.A single voxel is represented as a Gaussian whose mean is the voxel value and whose variance is zero, and a small constant ($\epsilon = 10^{-6}$) in the KL loss keeps it finite.
\begin{equation}
\mathcal{L}_{\mathrm{gauss}} = \tfrac{1}{2}\log\hat{\sigma}^2
+ \frac{(\mu-\hat{\mu})^2+\sigma^2}{2\hat{\sigma}^2} -\frac{1}{2}\log\sigma^2 - \tfrac{1}{2}
\end{equation}

\textbf{Non-parametric modeling} 
uses a discrete distribution to match the target distribution. Let the target distribution denotes as $q=(q_0,\ldots,q_{n})$ and the predicted distribution by $p=(p_0,\ldots,p_{n})$, where $q_i$ and $p_i$ represent the probabilities of the $i$-th bin. Both distributions satisfy $q_i,p_i\ge0$ and $\sum_{i=0}^{n}q_i=\sum_{i=0}^{n}p_i=1$.
The model is optimized by minimizing the Kullback--Leibler (KL) divergence between the two discrete distributions:
\begin{equation}
\mathcal{L}_{\mathrm{KL}}
=
D_{\mathrm{KL}}(q\|p)
=
\sum_{i=0}^{n}
q_i\log\frac{q_i}{p_i}.
\end{equation}

\begin{figure}[t]
\centering   
\includegraphics[width=\linewidth]{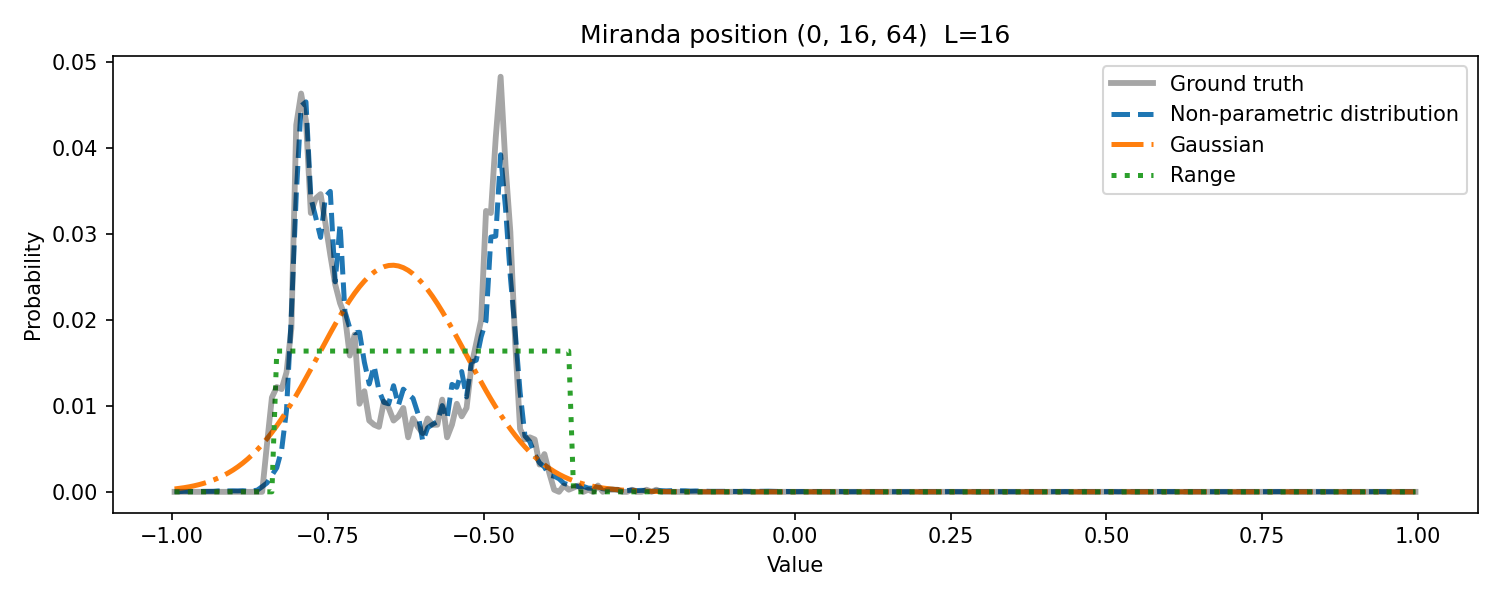}
\vspace{-5mm}
\caption{%
A bimodal distribution from a 16x16x16 block of the Miranda dataset, modeled by different training modes. The ground-truth distribution is computed and compared with range, Gaussian, and non-parametric modeling.}
\label{fig:why_using_discrete_distribution}
\end{figure}

Unlike range and Gaussian modeling, the non-parametric representation can capture complex and multi-modal distributions without imposing a particular distribution family.
Figure~\ref{fig:why_using_discrete_distribution} illustrates the differences among these three representations for a bimodal distribution sampled from a 16 × 16 × 16 block of the Miranda dataset. 
The range representation captures the overall value interval, the Gaussian representation approximates the data distribution as a Gaussian, and the non-parametric representation preserves most of the structure of the underlying distribution.

\section{Spatial Block Sampling}
To learn the statistical distribution over spatial regions of volume data, sampling spatial blocks for training is critical. 
Unlike point-wise INRs, where each training sample corresponds to a single spatial coordinate and scalar value, distribution modeling introduces spatial blocks with different locations, dimensions, and scales.

How to sample the blocks determine which types of spatial blocks that model observes during the training and can substantially affect both the block distribution prediction and the final point-wise volume reconstruction.
To understand this effect, we begin by examining the sampling space of spatial block and point out that the uniform sampling approach bias toward three-dimensional blocks which lead to low reconstruction quality of the 3D volume.
To address this imbalance, we use multi-scale block sampling, which restricts the sampling space to a hierarchical set of cubic blocks and provides a structured representation. 

\subsection{Sampling Space of Spatial Block}

\begin{figure}[hbt!]
\centering   
\includegraphics[width=\linewidth]{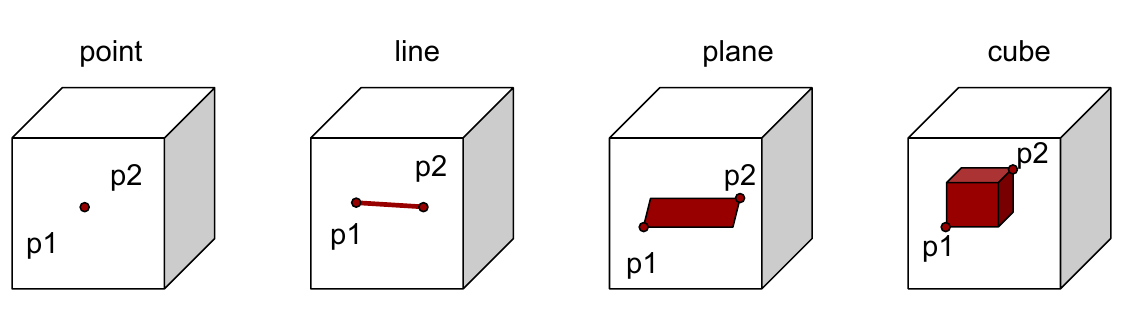}
\vspace{-5mm}
\caption{Spatial region construction through two-corner sampling by selecting two random points in a volume.}
\label{fig:volume_decomposition}
\end{figure}

Assuming a 3D volume with X, Y, Z coordinates, randomly selecting two coordinate points from the volume will construct a point if they overlap along all three axes, a line if they differ along one axis, a plane if they differ along two axes, and a cube if they differ along all three axes, as shown in Figure ~\ref{fig:volume_decomposition}. 
Except for a point that constructs a delta function, the other three spatial region can construct a distribution. 
To model the distribution, the input to the INR will be the coordinates of two points, and the output will be a distribution of values.
A challenge of this distribution modeling approach is the number of potential samples that need to be learned. 
For a volume with shape $(N, N, N)$, the number of points is equal to $N^3$, the number of lines is $3\cdot N^2 \binom{N}{2}$, the number of planes is $3 \cdot N \binom{N}{2}^2$, and the number of cubes is $\binom{N}{2}^3$. 
Such a sampling strategy will lead to point cases having up to $O(N^3)$ fewer samples than cube cases, making it difficult to train an INR for a 3D volume with good reconstruction quality due to the significantly smaller number of point cases. 
For example, a \(100^3\) volume contains \(10^6\) points but approximately \(1.21\times10^{11}\) distinct cuboids.
Uniform sampling over this space would therefore severely underrepresent point samples during training, potentially compromising the INR's ability to reconstruct fine-grained spatial details accurately.


This imbalance is particularly problematic when the INR is expected to support both block distribution prediction and conventional volume reconstruction. 
Since point-wise reconstruction corresponds to the single-point case, insufficient point samples can lead to poor reconstruction accuracy.
Therefore, although two-point sampling naturally represents arbitrary spatial regions, uniformly sampling from this space can be problematic for jointly learning point-wise values and multi-scale block distributions without additional control over the sampling strategy.

\subsection{Multi-scale Spatial Block Sampling}
\label{sec:msbs}
To address the sampling imbalance of uniform sampling, we adopt a multi-scale block sampling strategy. Instead of sampling arbitrary pairs of coordinates, we construct training blocks from a multi-scale decomposition of the volume. 
Each training sample consists of a spatial block at scale $\ell$, its location within the volume, and the target distribution computed from the voxels contained in that block. By conditioning the INR on blocks at multiple scales, a single network can learn both point values and block-level value distributions. As illustrated in Figure~\ref{fig:tree_block_distribution_prediction}, at $\ell$ = 1, a block corresponds to an individual voxel and the distribution degenerates to a point value. 
At larger scales, the target represents the distribution of values within the corresponding spatial region. 
The volume is represented at a set of cubic scales \(\ell \in \{1, \ldots, \frac{N}{8}, \frac{N}{4}, N\}\), ranging from individual voxels to the entire volume.

During the sampling, the stride s between blocks controls the overlap between neighboring blocks:  \(s=\ell\) corresponds to disjoint sampling, and \(s<\ell\) produces joint blocks. In each the experiment, the stride s is often fixed across different block scale.
In the \textbf{disjoint} sampling case, each scale partitions the volume into disjoint \(\ell \times \ell \times \ell\) blocks, forming a classical octree across scales.
More generally, \textbf{joint} sampling allows neighboring blocks to share a portion of their voxels. 
The stride therefore controls the sampling density and spatial coverage at each scale. 
Small strides provide denser coverage of the space,  disjoint sampling provides a compact hierarchical decomposition of the volume.  
These sampling choices affect the properties of the training data, leading to different model behavior during block distribution prediction which will be examined in next section.
\section{Properties of Block Distribution Modeling}
Previous section has discussed the multi-scale spatial block sampling under disjoint and joint setting. 
Here, we examine how these sampling strategies affect distribution modeling quality in three ways.
First, we study how spatial scale influences block-distribution learning. 
Second, we evaluate whether the learned representation generalizes to spatial regions and scales not observed during training. 
Finally, we compare joint and disjoint learning to assess the trade-off between block-distribution prediction and point-wise reconstruction.


\subsection{Experiment Setting}
\begin{figure}[t]
\centering   
\includegraphics[width=\linewidth]{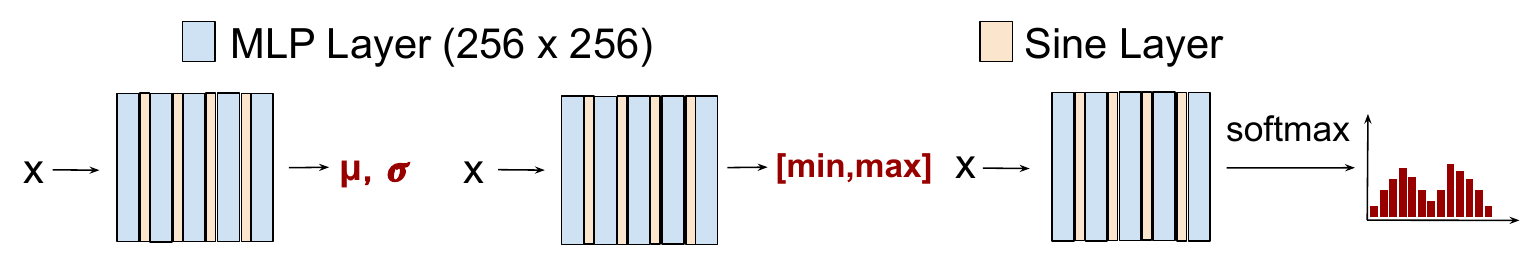}
\caption{The architecture used to train INR for the statistical distribution summary of volume blocks}
\label{fig:inr_architecture_distribution}
\end{figure}

We use a coordinate-based multi-layer perceptron (MLP) with sinusoidal activation functions for all experiments unless other specified. 
The network consists of five layers, each with a width of 256 and the final predicted histogram has 256 bins for non-parametric modeling.
The main INR architecture used to train with each statistical summary can be described in Figure~\ref{fig:inr_architecture_distribution} which shows the INR architecture used for each statistical summary in this study.
We use a batch size of 32,768 and train each model for 20,000 optimization steps
using the Adam optimizer with a learning rate of $10^{-4}$. 
All experiments are performed on an NVIDIA L40S GPU with 48 GB of memory. 
We summarize the data used for evaluation in Table~\ref{tab:datasets}.

\begin{table}[b]
  \centering
  \caption{Detailed description of datasets and compression ratio with the distribution INR.}
  \label{tab:datasets}
  \begin{tabular}{llrrr}
    \toprule
    Dataset   & Dimension                   & Type    & Raw size & Compression \\
    \midrule
    Miranda   & $256 \times 256 \times 256$ & float32 & 64.0\,MB  & $50.7\times$  \\
    TACC      & $256 \times 256 \times 256$ & float32 & 64.0\,MB  & $50.7\times$  \\
    Foot      & $256 \times 256 \times 256$ & uint8   & 16.0\,MB  & $12.7\times$  \\
    CSAFE     & $302 \times 302 \times 302$ & uint8   & 26.3\,MB  & $20.8\times$  \\
    HCCI      & $560 \times 560 \times 560$ & float32 & 670.0\,MB & $531.0\times$ \\
    Hurricane & $500 \times 500 \times 100$ & float32 & 95.4\,MB  & $75.6\times$  \\
    \bottomrule
  \end{tabular}
\end{table}

\subsection{Generalization of Distribution Modeling}~\label{sec:generalization}
For scientific data compression, INR~\cite{lu2021compressive} can be considered as a technique to overfit the data.
However, the number of possible blocks across different locations and scales is substantially large. 
Exhaustive training over all blocks with an implicit neural representation is computationally infeasible. 
However, our study finds that an INR trained on a sparse subset of blocks can gain generalization ability and accurately predict distributions for regions not observed during training.
We examine generalization in two perspectives: spatial generalization, in which the model predicts distributions at unseen spatial locations for a fixed block size, and scale generalization, in which the model predicts distributions for block sizes excluded from training.

\textbf{Spatial Generalization}.
We start by evaluating whether the INR distribution prediction generalizes beyond spatially sampled training blocks. 
We select block sampling that varies the stride between neighboring training blocks. 
A stride greater than one leaves intermediate block locations unseen during training and uses them as the test set. 
Thus, increasing the stride increases the spatial distance between observed training blocks and makes the interpolation task more difficult. 
We report the KL divergence score between the predicted and ground-truth distributions for both training and test blocks.

\begin{figure}[t]
\centering   
\includegraphics[width=\linewidth]{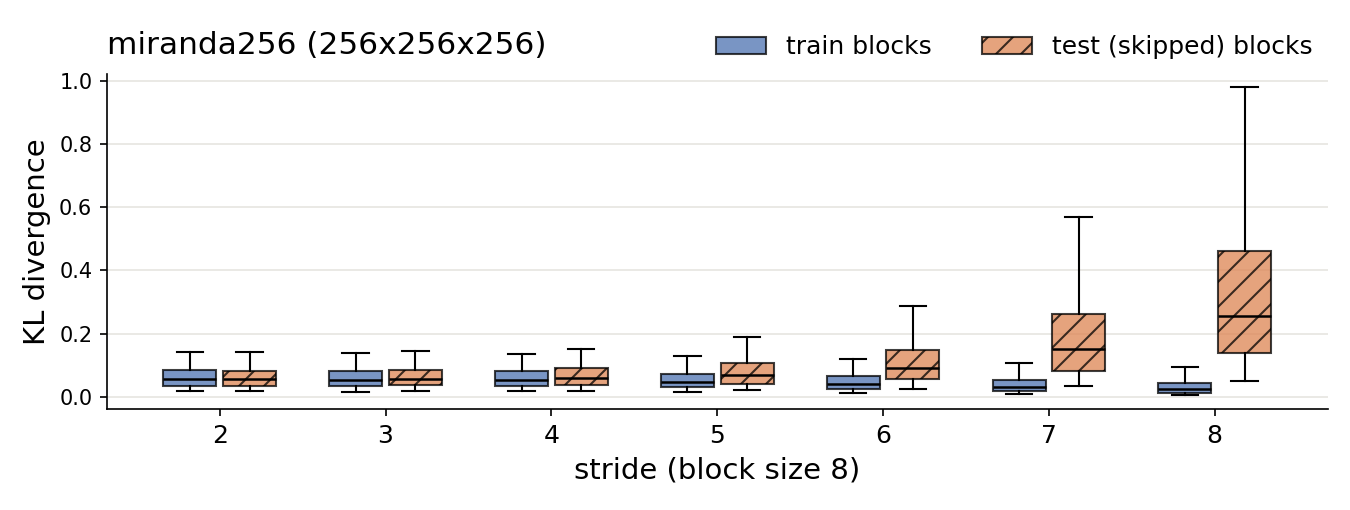}
\includegraphics[width=\linewidth]{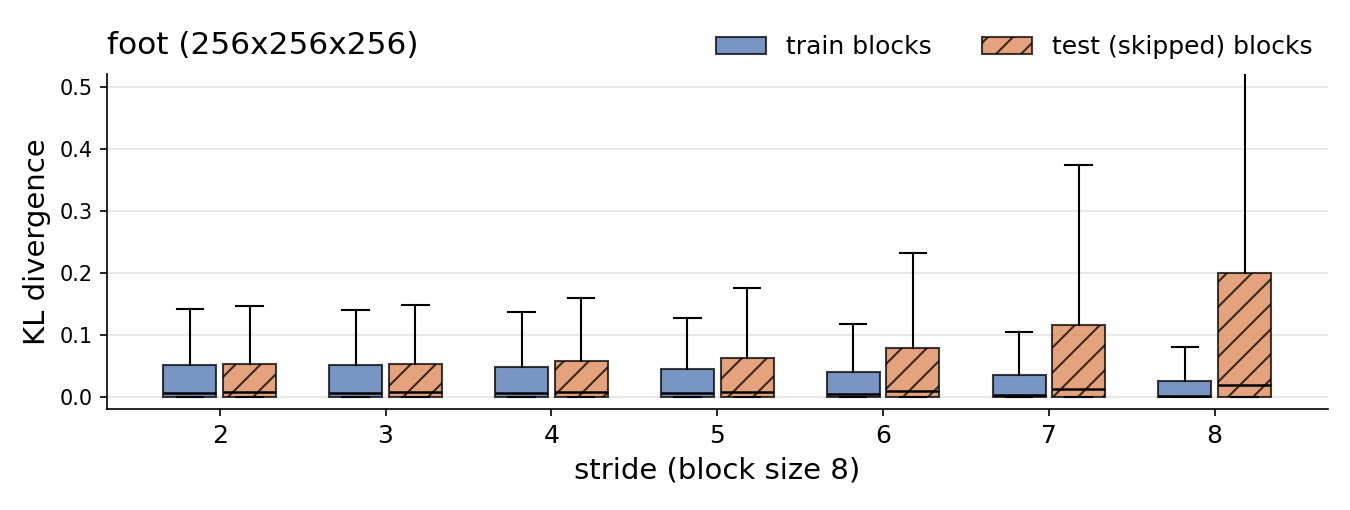}
\caption{Spatial generalization of block distributions prediction at block size 8. As the training stride increases, the KL divergence on unseen test blocks increases, indicating reduced generalization when training blocks are more sparsely sampled.}
\label{fig:stride_4_8_16_boxplot}
\end{figure}

Figure~\ref {fig:stride_4_8_16_boxplot} shows the results for a block size of 8 from the Miranda and foot dataset. When the stride is small relative to the block size, the training and test errors remain similar, indicating that the INR can interpolate distributions to nearby unseen block locations. 
When the stride is less than approximately half of the block size in this dataset, the test distributions can be predicted with accuracy close to that of the training distributions. 
As the stride increases, however, the test KL divergence increases while the training error remains relatively low. 
This growing generalization gap indicates that interpolation becomes less reliable as the spatial separation between training blocks increases. 
Consequently, when training blocks are sampled densely, the distribution field varies smoothly between observed locations and the INR can interpolate it effectively. 
Increasing the stride reduces the overlap between neighboring training blocks and leaves larger spatial gaps to interpolate, resulting in higher prediction error at unseen locations.


\begin{figure}[t]
\centering  
\includegraphics[width=\linewidth]{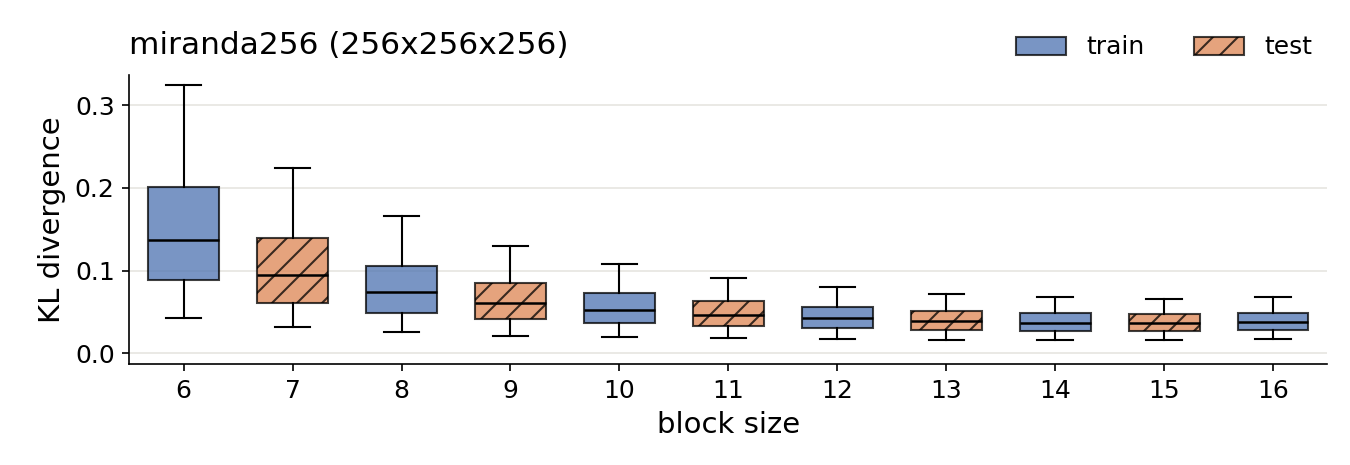}
\includegraphics[width=\linewidth]{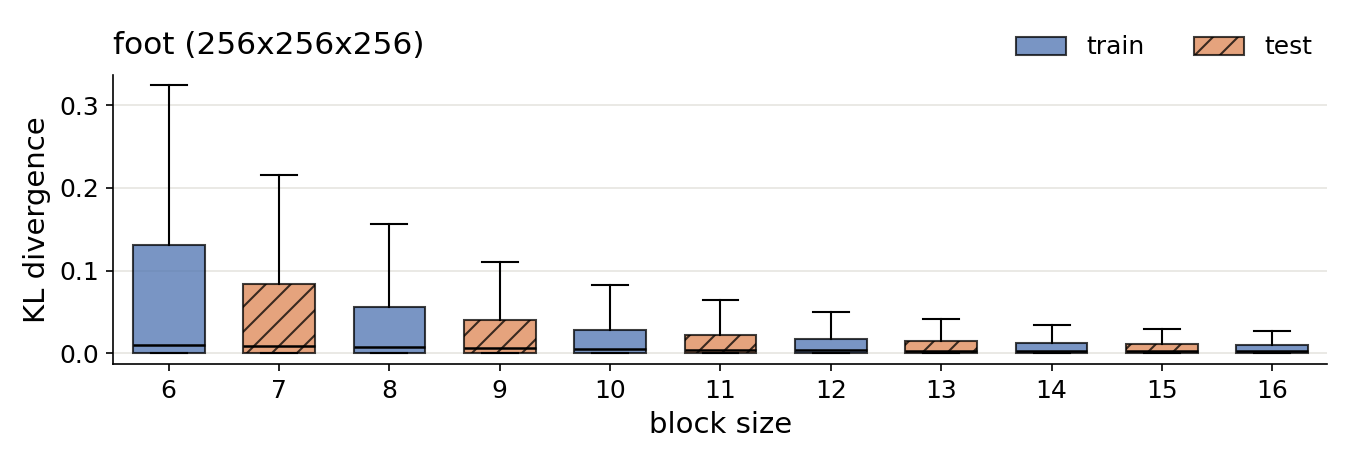}
\caption{Block Scale Generalization. Models are trained on block sizes 6, 8, 10, 12, 14, and 16. The evaluation is performed over unseen intermediate block sizes 7, 9, 11, 13, and 15.}
\label{fig:cross_block_interpolation}
\end{figure}

\textbf{Block Scale Generalization}.
We examine whether the model can interpolate to block sizes that are absent during training. 
We train on even block sizes \(\ell\in\{6,8,10,12,14,16\}\) and evaluate on the intermediate sizes \(\ell\in\{7,9,11,13,15\}\).
Figure~\ref{fig:cross_block_interpolation} shows that the distribution prediction quality quantified by KL-divergence.
For the evaluation of the trained model, we evaluate the models' performance on train and test dataset with 10000 randomly select block with specific block scale.
Overall, the model captures the distribution of both models show similar trend.
The overall distribution prediction increase with the block size and leads to smaller KL-divergence score in both training and test dataset.
Furthermore, the trained INR demonstrate good interpolation ability over the block size that is not observed during the model training.
For block size 7, 9, 11, 13, 15, the block distribution prediction quality is often site in the middle of their neighborhood block size.
From both experiments above, we can see that the INR does not need to observe every possible block during training. 
It can interpolate block distributions to unseen locations when the training blocks provide sufficient spatial coverage.
From the above observation, we often observe that the quality of small block distribution is often worse than large block. One follow up question will be whether the prediction quality of large block is often better than small block. What is the underline mechanism that cause this outcome.



\subsection{Properties of Block Distribution Modeling}

To model the block-wise distribution prediction, one important perspective is to understand how the block size affects distribution prediction performance. 
To demonstrate the size effect, we illustrate the problem through block size \(\ell\in\{4,8,16, 32\}\) on the Miranda and Foot datasets.
In this experiment, we use joint-block training, in which each block has a portion of overlap with other blocks. For each size, training blocks are sampled with a stride of 2, and intermediate block locations unseen during training are reserved for testing. 
To measure prediction quality, we quantify prediction error using the KL divergence between the predicted and ground-truth block distributions.

\begin{figure}[t]
\centering   
\includegraphics[width=\linewidth]{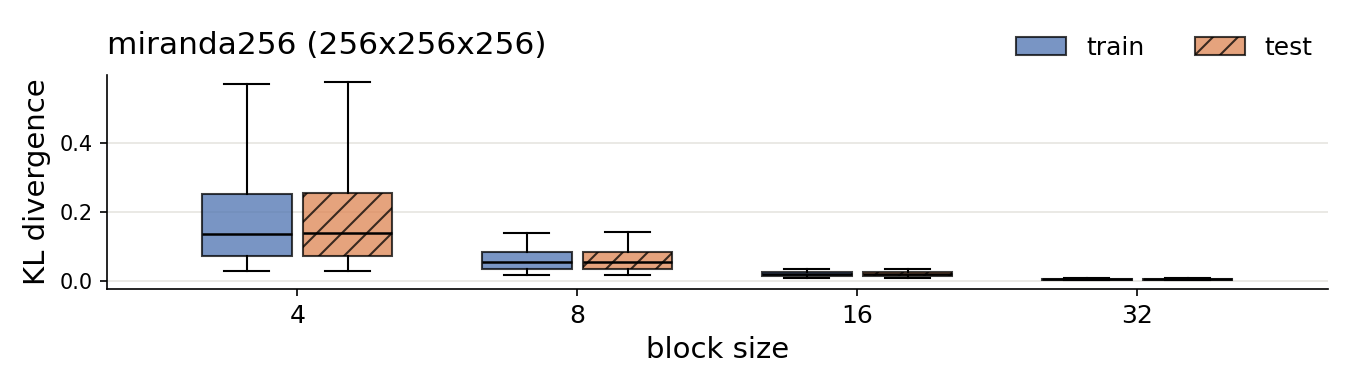}
\includegraphics[width=\linewidth]{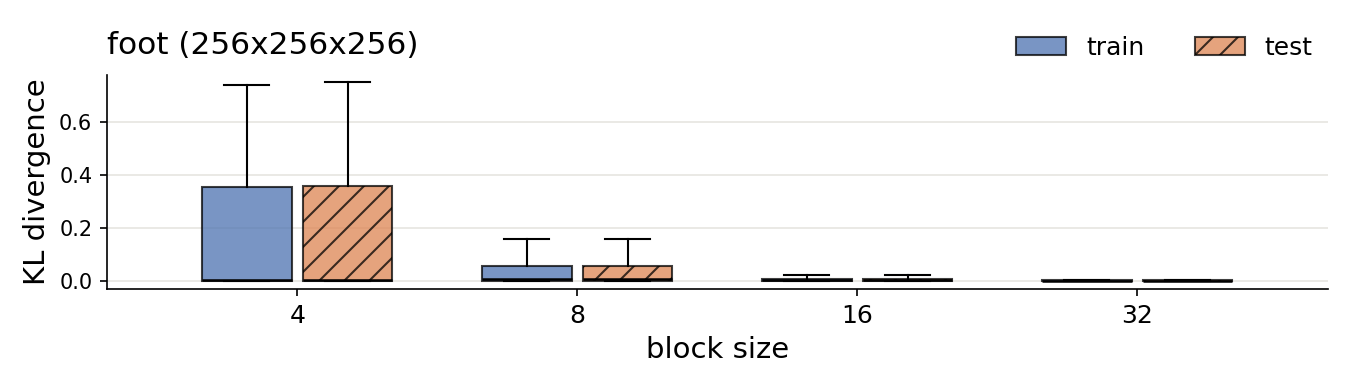}
\caption{The INR intends to capture a better distribution quality from a bigger block size than a smaller one.}
\label{fig:stride_4_8_16_indenpendent_boxplot}
\end{figure}

The evaluation results are demonstrated in Figure~\ref{fig:stride_4_8_16_indenpendent_boxplot}, which compares the prediction quality for block sizes 4, 8, 16, and 32. 
From the evaluation on both datasets, the KL divergence decreases as the block size increases for both the training and test sets. 
In particular, block size 4 exhibits substantially larger and more dispersed KL-divergence values than block sizes 8, 16, and 32. 
The block size 32 has the lowest KL-divergence score, which demonstrates the highest prediction performance.
These results demonstrate that the INR models' distributions associated with larger blocks are more accurate than those associated with smaller blocks.

One way to explain this behavior can contribute to the spatial variation of block distributions, together with the spectral bias~\cite{tancik2020fourier,vasconcelos2022uncertainr,rahaman2019spectral} of neural networks. 
As implicit neural representation intent to learn smooth feature instead of high frequency feature.
Although, a large block may contain a more complex distribution than a small one, the distributions of neighboring large blocks tend to vary more smoothly with spatial position. 
In contrast, shifting a small block by a short distance can substantially change the values within the block, resulting in faster spatial variation in the corresponding distributions.
Thus, for a fixed stride distance during the sampling, increasing block size reduces the maximum possible change between neighboring histograms.



An experiment measures the KL divergence between a spatial block and its neighboring blocks distribution can help to verify this hypothesis. 
For Miranda, the mean neighboring-block KL divergence score (smaller is better) decreases with block size: $\mu_{4}=7.163 > \mu_{8}=4.789 > \mu_{16} = 3.238$. The similarity observation can also be observed for the foot dataset: $\mu_{4}=2.136 > \mu_{8}=0.899 > \mu_{16} = 0.738$.
Thus, as block size increases, neighboring block distributions become increasingly similar, and the signal becomes smoother at larger scales. 


\subsection{Multi-scale Distribution Modeling}
\label{sec:disjoint_partition}

\textbf{Multi-scale data distribution modeling} like an Octree, is a common approach to represent scientific data.
However, using only the disjoint blocks of an octree structure introduces a substantial imbalance in the number of training samples available at different scales. 
For a volume of block size $N^3$, the number of disjoint blocks decreases cubically with block size, where the finest level contains $N^3$ point samples. 
Consequently, coarse-scale distributions are represented by far fewer training samples than fine-scale values.
This imbalance affects the model's ability to capture prediction quality across different scales. 
For example, the block size 8 has only $0.2\%$ samples compared with block size 1.

\begin{figure}[b]
\centering   
\includegraphics[width=\linewidth]{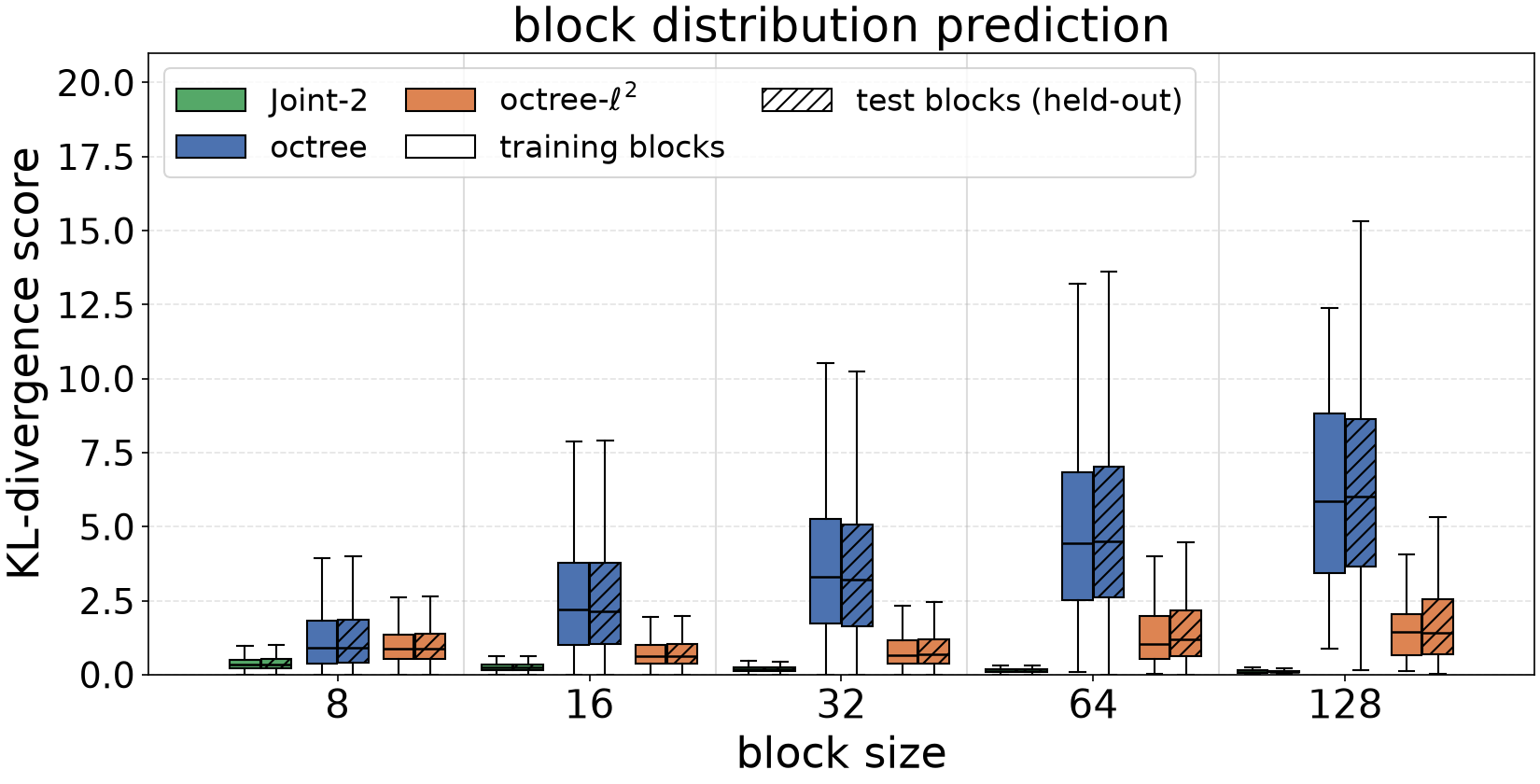}
\vspace{-5mm}
\caption{KL divergence between true and predicted block histograms on Miranda for sliding-window (green), octree (blue), and $\ell^2$-weighted octree (orange) training. Only sliding-window training is accurate on both: octree fails to learn the block level, and octree-$\ell^2$ weighting fits the training blocks but generalises worse as block size grows.}
\label{fig:octree_sampling_hierachy}
\end{figure}

To understand the impact of such an observation, we train the INR with block distributions at scales $\ell \in \{1, 8,16,32,64,128\}$ together. 
We first use the disjoint hierarchical partition directly, assigning equal weight to every training sample.
As shown by the \emph{octree} results in Figure~\ref{fig:octree_sampling_hierachy}, the model's prediction quality is poor and produces a substantially larger KL divergence score than joint sampling. 
The problem is particularly apparent at coarser scales, where only a small number of distinct blocks are available during training.
A conventional approach to mitigate this imbalance is to increase the contribution of coarse-scale blocks to the training objective loss. 
For a block with size $\ell$, we assign its distribution loss a weight proportional to $\ell^2$.
As shown by the \emph{octree-$\ell^2$} results in Figure~\ref{fig:octree_sampling_hierachy}, reweighting substantially reduces the KL divergence on the training blocks, particularly at larger block sizes. 
This indicates that part of the poor coarse-scale performance under uniform weighting arises because the relatively small number of coarse blocks contributes insufficiently to the optimization objective.

However, loss reweighting changes the importance of existing samples; it does not introduce additional spatial observations. 
Although the weighted model fits the observed blocks more accurately, its prediction error remains substantially higher, and the generalization gap becomes more pronounced at larger block sizes.
Reweighting can balance the influence of different scales during optimization, but it cannot compensate for the limited disjoint partition.
To examine the effect of spatial coverage, we compare the disjoint with the joint sampling strategy. The joint sampling strategy generates neighboring blocks with a stride of 2, providing substantially more observations of how a block distribution changes with spatial location. 
As shown in Figure~\ref{fig:octree_sampling_hierachy}, joint sampling training maintains low KL divergence for both training and held-out blocks across the evaluated scales. 
This result is consistent with the spatial-generalization experiment in Section~\ref{sec:generalization}: densely sampled neighboring blocks provide a smoother distribution field from which the INR can interpolate to unseen locations.

These results reveal an important distinction between \emph{scale
balance} and \emph{spatial coverage} in multi-scale distribution
modeling. Disjoint octree sampling provides a compact hierarchical decomposition, but the number of available samples decreases rapidly with block size, and the sampled locations become increasingly sparse.
Loss reweighting mitigate the imbalance between scales and improves fitting of the observed blocks, but does not resolve the lack of spatial coverage of the volume block.
In contrast, joint sampling strategy provides the spatially dense observations required for accurate interpolation to unseen regions.

\textbf{Modeling point-wise reconstruction with multi-scale distribution} is under-explored in the literature.
At the end, we examine whether the INR's original ability to represent point-wise scalar values will be affected by integrating the block distribution modeling.
We compare the proposed block-based models with the classical point-wise regression INR.
The regression baseline maps a spatial coordinate $(x,y,z)$ directly to a scalar value and is optimized using an MSE loss.
In contrast, the block models are jointly trained over block sizes $\{1,8,16,32,64,128\}$, where a block of size $1$ corresponds to scalar value prediction. 
We evaluate three statistical representations: non-parametric distribution, range, and Gaussian modeling. 
For the block models, we additionally compare sliding-window sampling, disjoint octree sampling, and the $\ell^2$-weighted octree strategy introduced in Section~5.4.

Table~\ref{tab:voxel-psnr} reports the point-wise reconstruction PSNR on four datasets.
Overall, jointly learning block-level statistics does not necessarily
prevent the INR from maintaining high-quality point-wise
reconstruction. In particular, the non-parametric distribution model
provides reconstruction quality close to the conventional regression
baseline across the evaluated datasets. On Miranda, for example, the
regression baseline achieves $43.62$~dB, while distribution modeling
with sliding-window sampling achieves $42.43$~dB. On Foot, the
corresponding values are $31.51$~dB and $31.27$~dB. On TACC, the
distribution model reaches $49.14$~dB, compared with $48.47$~dB for
the point-wise regression baseline.

The effect of joint modeling, however, depends on how the block
statistics are represented. Range and Gaussian modeling exhibit larger variation in reconstruction quality across datasets. For example, on CSAFE, sliding-window range modeling achieves $39.27$~dB, close to the $40.18$~dB regression baseline, whereas the non-parametric and Gaussian models achieve $33.84$~dB and $32.40$~dB, respectively.
Conversely, on TACC, Gaussian modeling achieves $51.46$~dB, exceeding the $48.47$~dB regression result. These differences indicate that no single statistical parameterization produces the same reconstruction behavior across all datasets.

The sampling strategy also affects point-wise reconstruction.
Consistent with the block-distribution results in Section~5.4,
$\ell^2$-weighted octree training generally produces lower
reconstruction PSNR than either sliding-window or unweighted octree
training. For example, on Miranda, the distribution model decreases
from $42.43$~dB with sliding-window sampling to $37.12$~dB with
weighted-octree sampling. Similar degradation can be observed for the
range and Gaussian representations. Increasing the contribution of
large blocks therefore improves the fitting of coarse-scale
distributions, as observed in Figure~\ref{fig:octree_sampling_hierachy}, but can simultaneously reduce
the optimization emphasis placed on the finest-scale point samples.

These results demonstrate a trade-off in jointly representing point-wise values and multi-scale block statistics. 
A single INR can support both tasks while retaining competitive point-wise reconstruction quality, but the resulting balance depends on both the statistical representation and the sampling strategy.
In particular, aggressively reweighting coarse-scale distributions can improve block-level fitting at the expense of point-wise reconstruction.
Joint sampling avoids this explicit reweighting while providing dense spatial observations, and therefore provides a useful balance between block-distribution learning and point-wise reconstruction in our experiments.
\begin{table}[t]\label{tab:distribution_block_psnr}
\centering
\setlength{\tabcolsep}{4pt}
\caption{Per-voxel reconstruction PSNR (dB).
\emph{Regression} maps a coordinate $(x,y,z)$
to a scalar with an MSE loss, using the same SIREN backbone.
Block models are trained on block sizes $\{1,8,16,32,64,128\}$.
\emph{Joint}: joint blocks at stride 2.
\emph{Octree}: disjoint blocks with equal loss weights.
\emph{Octree-$\ell^2$}: disjoint blocks with $\ell^2$ loss weights.
Best block-model result per dataset in bold.}
\label{tab:voxel-psnr}

\begin{tabular}{@{}llcccc@{}}
\toprule
& & & \multicolumn{3}{c}{Block model} \\
\cmidrule(l){4-6}
Dataset & Output & Regression & Joint-2 & Octree & Octree-$\ell^2$ \\
\midrule

Miranda
  & Scalar       & 43.62 & -- & -- & -- \\
  & Distribution & -- & \textbf{42.43} & 40.77 & 37.12 \\
  & Range        & -- & 40.37 & 41.15 & 29.19 \\
  & Gaussian     & -- & 40.15 & 41.78 & 34.06 \\

\addlinespace
TACC
  & Scalar       & 48.47 & -- & -- & -- \\
  & Distribution & -- & 49.14 & 46.72 & 46.48 \\
  & Range        & -- & 46.10 & 47.20 & 38.74 \\
  & Gaussian     & -- & 51.46 & \textbf{51.69} & 42.87 \\

\addlinespace
Foot
  & Scalar       & 31.51 & -- & -- & -- \\
  & Distribution & -- & 31.27 & \textbf{31.37} & 28.99 \\
  & Range        & -- & 31.06 & 31.25 & 26.76 \\
  & Gaussian     & -- & 30.13 & 29.91 & 24.28 \\

\addlinespace
CSAFE
  & Scalar       & 40.18 & -- & -- & -- \\
  & Distribution & -- & 33.84 & 34.38 & 30.59 \\
  & Range        & -- & 39.27 & \textbf{39.72} & 26.35 \\
  & Gaussian     & -- & 32.40 & 28.02 & 20.62 \\

\bottomrule
\end{tabular}
\end{table}

\textbf{Training and Inference Cost}
is the final part of our evaluation measurement. During sampling, the range mode computes the minimum and maximum values for each block, the Gaussian mode computes the block’s mean and variance, and the distribution mode constructs a full histogram. As shown in Table~\ref{tab:timing}, the range and Gaussian modes have nearly identical total training times (38.9 seconds), while the distribution mode takes 173.6 seconds—about 4.5 times longer.
The per-step timings show that this increase is primarily due to sampling: the distribution mode takes 341.0 ms per step, compared with 73.1 ms for range and Gaussian. Its model training time is also slightly higher (5.72 ms per step versus about 4.4 ms), but this difference is much smaller. Inference is similarly fast across all three modes, ranging from 1.178 to 1.679 ms at a batch size of 32,768. Thus, the distribution mode’s main additional cost comes from computing full histograms during sampling, in exchange for representing the full block distribution rather than only its minimum and maximum or its mean and variance of gaussian distribution. 
The following evaluation mainly focus on the application of non-parametric distribution prediction given its ability to provide rich information about a block and its potential broader applications.

\begin{table}[t]
\centering
\small
\caption{Training and inference time on Miranda (mean $\pm$ std over 9 runs after discarding one warm-up run) with 500 optimization steps per run. Sample: time per step spent on sampling. Model: time per training step spent on forward and backward.}
\label{tab:timing}
\resizebox{\columnwidth}{!}{%
\begin{tabular}{lcccc}
\toprule
Mode & Sample (ms/step) & Model (ms/step) & Train (s) & Inference (ms) \\
\midrule
range & $73.1\pm0.2$ & $4.40\pm0.01$ & $38.9\pm0.1$ & $1.205\pm0.004$ \\
gaussian & $73.3\pm0.2$ & $4.43\pm0.01$ & $38.9\pm0.3$ & $1.178\pm0.003$ \\
distribution & $341.0\pm1.5$ & $5.72\pm0.01$ & $173.6\pm0.7$ & $1.679\pm0.000$ \\
\bottomrule
\end{tabular}%
}
\end{table}

\subsection{Generalization across INR Architectures}
Our distribution modeling framework is not tied to a particular INR
architecture. Unlike range-analysis~\cite{sharp2022spelunking, li2024improving} which range queries don't interact well with sinusoidal activations, and it is unclear how to apply this analysis to more complex activation function~\cite{saragadam2023wire}.
Instead, our method learns block distributions directly from spatial queries and their corresponding target distributions, without restricting the model to a specific architecture or activation function.
Therefore, the same distribution-prediction objective can be incorporated into different INR architectures without modifying their internal network structure.

To evaluate this architecture flexibility, we apply our distribution modeling framework to five representative INR architectures: WIRE~\cite{saragadam2023wire}, SIREN~\cite{sitzmann2020implicit}, ReLU with Fourier features~\cite{tancik2020fourier}, Gauss~\cite{ramasinghe2022beyond} and FINER~\cite{liu2024finer}. All models use the same 6-D diagonal-corner representation $(x_1,y_1,z_1,x_2,y_2,z_2)$ to specify a spatial block and are trained under the same distribution-modeling setting.
We evaluate both block-distribution accuracy and point-wise reconstruction quality. 
Block-distribution accuracy is measured using the mean KL divergence
between predicted and ground-truth distributions at block size $\ell=16$,
while reconstruction quality is measured using PSNR over the full volume.

Table~\ref{tab:arch_comparison} shows that all five architectures can learn
both block distributions and point-wise values with the same 6-D block encoding. 
WIRE achieves the lowest block KL divergence on Miranda and csafe, followed by SIREN. 
On HCCI, SIREN achieves the lowest KL, closely followed by FINER and WIRE. 
The ReLU network with Fourier features has the highest KL on all three datasets, at more than twice
that of the best model. 
For point-wise reconstruction, WIRE achieves the highest PSNR on every dataset. 
The differences are negligible on HCCI,
where PSNR ranges only from $55.57$ to $55.83$\,dB, but are larger on Miranda ($38.73$ to $46.90$\,dB) and CSAFE ($35.06$ to $38.24$\,dB). Higher point-wise accuracy does not always imply a more accurate block distribution: FINER has a higher PSNR than SIREN on all three datasets, but also a higher block KL.

These results indicate that block-distribution prediction is not specific to
the SIREN and ReLU + Fourier architecture used in our primary experiments. 
Architectures with different activation functions can also learn the same multi-scale distribution representation while preserving high-quality point-wise reconstruction. 
This architecture independence allows distribution modeling to be incorporated into different INR backbones according to the requirements of the downstream application.

\begin{table}[t]
\centering
\caption{Architecture comparison for block-distribution modeling on
HCCI, Miranda , and CSAFE. All models are trained in distribution mode on scales
$\ell\in\{1,16\}$ with stride 2. Block KL is the mean KL divergence at $\ell=16$ ; PSNR (dB) is measured on the full grid reconstruction.}
\label{tab:arch_comparison}
\footnotesize
\setlength{\tabcolsep}{6pt}
\begin{tabular}{@{}lcccccc@{}}
\toprule
& \multicolumn{2}{c}{\textsc{hcci\_oh}}
& \multicolumn{2}{c}{\textsc{miranda}}
& \multicolumn{2}{c}{\textsc{csafe}} \\
\cmidrule(lr){2-3} \cmidrule(lr){4-5} \cmidrule(l){6-7}
Model & KL (16) & PSNR
      & KL (16) & PSNR
      & KL (16) & PSNR \\
\midrule
SIREN   & \textbf{0.0029} & 55.65          & 0.1141          & 44.01          & 0.0146          & 35.06 \\
WIRE    & 0.0034          & \textbf{55.83} & \textbf{0.0957} & \textbf{46.90} & \textbf{0.0131} & \textbf{38.24} \\
Fourier & 0.0076          & 55.57          & 0.2093          & 38.73          & 0.0284          & 35.12 \\
FINER   & 0.0031          & 55.80          & 0.1310          & 45.69          & 0.0158          & 37.20 \\
Gauss   & 0.0048          & 55.74          & 0.1432          & 43.64          & 0.0192          & 36.33 \\
\bottomrule
\end{tabular}
\end{table}

\section{Application}
By incorporating distribution modeling into the implicit neural representation, the model supports spatial region statistical queries beyond point-wise reconstruction. 
A predicted spatial block distribution provides statistical information that guides decisions about where and what to query.
We demonstrate the query reduction and speedup of this representation in multiple use cases, including efficient Iso-value query, entropy-guided adaptive volume refinement, distribution-based active region refinement, feature tracking with time series volume and uncertainty quantification.

\subsection{Value Range Query}
Iso-value query is a common task in scientific visualization, but locating a target iso-value of a volume often requires dense INR queries.
The point-wise queries can be expensive, particularly when the target iso-value occupies only a small fraction of the volume.
The spatial block distribution modeling enables INR to perform a coarse-to-fine query strategy that queries block distributions to locate region of interest before performing expensive voxel-level evaluation.

In our data representation, the iso-value query is phrased as a range query.
Given a target iso-value ($v$), we first query the predicted distribution of coarse level block in a volume.
A block is retained only when its predicted distribution indicates that values near ($v$) occur within the block; otherwise, the entire block is pruned without accessing its individual voxels. 
We use a  interval ($v \pm \delta$)  query around the target iso-value. The  $\delta$ in this study  control the trade-off between query reduction and the risk of incorrectly pruning relevant blocks. 
If the interval $[v - \delta, v + \delta]$  probability density over this region $> \tau =10^{-4}$,   the block is kept, pruned otherwise.
We then evaluate the retained blocks at the voxel level to query the iso-value and its related value interval.

The statistical distribution modeling enables block-level pruning for target feature queries, where blocks unlikely to contain a target feature can be excluded before point-wise evaluation. 
To evaluate the effectiveness of this pruning, we use precision and recall to measure the quality of the selected candidate voxels.
Let $\mathbb{G}$ be the set of ground-truth voxels, and $\mathbb{F}$ be the set of voxels returned by the search. 
To isolate the effect from the reconstruction error of the underlying INR, we use point-wise reconstruction volume of the same model as ground truth for computing precision and recall.
\begin{align}
\text{Precision} &= \frac{|\mathbb{F} \cap \mathbb{G}|}{|\mathbb{F}|}, &
\text{Recall}    &= \frac{|\mathbb{F} \cap \mathbb{G}|}{|\mathbb{G}|}.
\end{align}
The precision tells us, for the given queries, how many are the target value. 
The recall tells us how many ground-truth target values are selected. 
The ideal condition requires the recall close to $100\%$, which means all value equal to the target value, and the precision is as high as possible.
In our following study, our query strategy often prioritizes high recall to make sure that the pruning operation will not drop blocks that contain features. 

For iso-value extraction, maintaining high recall is particularly important because a false-negative block may remove part of the reconstructed volume. 
Table~\ref{tab:iso_sweep_miranda_hcci} reports results for 20 iso-values queried uniformly sampled from [-1,1] on the HCCI and Miranda datasets.  
On the HCCI dataset, recall is 1.0 for nearly all tested iso-values, and the query reduction reaches up to $1560.9\times$. 
On Miranda, the recall is above 0.990 for iso-values with ground-truth hits, while query reduction varies with the spatial prevalence of the queried value and reaches $61.6\times$ at $v=0.895$.

\begin{figure*}[hbt!]
\centering   
\includegraphics[width=\linewidth]{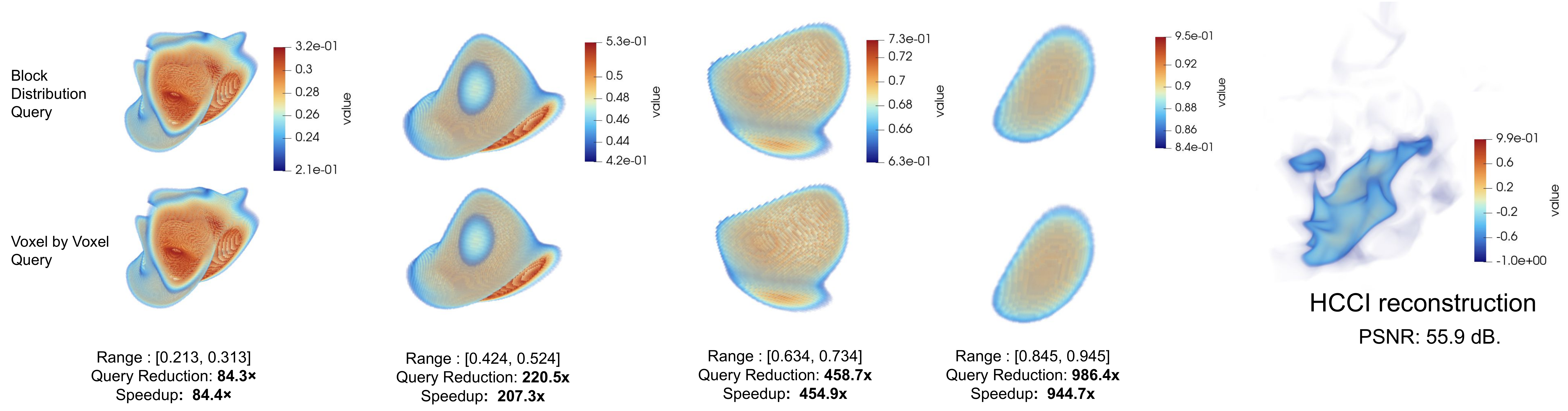}
\caption{Interval-volume queries on the HCCI reconstruction (PSNR: 55.9\,dB). Paired visualization of block distribution query and voxel by voxel reconstruction shows the results for four value ranges, from $[0.213,0.313]$ to $[0.845,0.945]$; the full reconstruction is shown at right. Across these examples, query reduction ranges from $84.3\times$ to $986.4\times$, with speedups from $84.4\times$ to $944.7\times$.}
\label{fig:isovalue_query}
\end{figure*}

These results show that our data representation can effectively prune blocks for iso-value queries. When the target iso-value is spatially sparse, large portions of the domain can be rejected using a single block-level query, substantially reducing the number of expensive point evaluations. 
The recall of iso-value queries is affected by the selected threshold. A threshold smaller than $\tau =10^{-4}$ leads to conservative queries with a high recall but a low query reduction. 
A large $\tau $ leads to aggressive queries, resulting in low recall but high query reduction and faster query.
With recall above 0.999, the difference between per-voxel queries and the result of the interval query is visually indistinguishable. As demonstrated in Figure~\ref{fig:isovalue_query}, for value range query [0.213, 0.313], [0.424, 0.524], [0.634, 0.734], and [0.845, 0.945] show that the distribution-guided query achieves a recall of 0.999 while reducing the number of queries up to 986x without loss the result visual quality. 

\begin{table}[htb]
  \centering
  \caption{Interval volume queries with the distribution model: 20 iso-values in $[-1,1]$, band $\pm0.05$, probability density threshold $10^{-4}$. Miranda $8^3$ blocks, HCCI $16^3$ blocks. Every voxel of a surviving block is queried; ground truth is the model's own per-voxel reconstruction. P = target voxels as a percentage of the whole volume, Rec.\ = recall (truncated to three decimals), Prec.\ = precision (target voxels / queried voxels), Q = query reduction ($\times$), T = time reduction ($\times$, mean of 10 runs). }
  \label{tab:iso_sweep_miranda_hcci}
  \footnotesize
  \setlength{\tabcolsep}{2pt}
  \begin{tabular}{@{}r rrrrr rrrrr@{}}
    \toprule
    & \multicolumn{5}{c}{Miranda} & \multicolumn{5}{c@{}}{HCCI} \\
    \cmidrule(lr){2-6} \cmidrule(l){7-11}
    Iso & P\% & Rec. & Prec. & Q & T & P\% & Rec. & Prec. & Q & T \\
    \midrule
    $-1.000$ & 3.02 & 0.999 & 0.119 & 3.9 & 4.0 & 96.97 & 1.000 & 0.979 & 1.0 & 0.9 \\
    $-0.895$ & 10.74 & 0.999 & 0.179 & 1.7 & 1.7 & 0.93 & 0.999 & 0.169 & 18.2 & 18.1 \\
    $-0.789$ & 24.64 & 0.999 & 0.302 & 1.2 & 1.2 & 0.30 & 0.999 & 0.078 & 25.6 & 25.6 \\
    $-0.684$ & 15.34 & 0.999 & 0.182 & 1.2 & 1.2 & 0.18 & 0.999 & 0.052 & 29.2 & 29.2 \\
    $-0.579$ & 13.61 & 0.999 & 0.176 & 1.3 & 1.3 & 0.15 & 1.000 & 0.048 & 32.0 & 31.7 \\
    $-0.474$ & 8.10 & 0.999 & 0.117 & 1.4 & 1.5 & 0.13 & 1.000 & 0.046 & 35.2 & 35.3 \\
    $-0.368$ & 6.30 & 0.999 & 0.103 & 1.6 & 1.7 & 0.12 & 1.000 & 0.046 & 37.2 & 37.3 \\
    $-0.263$ & 6.44 & 0.999 & 0.115 & 1.8 & 1.8 & 0.12 & 1.000 & 0.049 & 40.6 & 40.7 \\
    $-0.158$ & 4.64 & 0.999 & 0.103 & 2.2 & 2.2 & 0.12 & 1.000 & 0.050 & 41.6 & 41.7 \\
    $-0.053$ & 2.94 & 0.999 & 0.079 & 2.7 & 2.7 & 0.16 & 0.999 & 0.071 & 45.0 & 44.5 \\
    $+0.053$ & 2.18 & 0.999 & 0.067 & 3.1 & 3.1 & 0.30 & 1.000 & 0.155 & 50.7 & 50.5 \\
    $+0.158$ & 1.43 & 0.999 & 0.049 & 3.4 & 3.5 & 0.23 & 1.000 & 0.142 & 62.1 & 62.1 \\
    $+0.263$ & 0.95 & 0.999 & 0.044 & 4.6 & 4.7 & 0.16 & 1.000 & 0.136 & 84.3 & 84.4 \\
    $+0.368$ & 0.76 & 0.999 & 0.048 & 6.3 & 6.5 & 0.08 & 1.000 & 0.112 & 130 & 131 \\
    $+0.474$ & 0.35 & 0.999 & 0.028 & 7.8 & 8.1 & 0.05 & 1.000 & 0.105 & 221 & 207 \\
    $+0.579$ & 0.18 & 0.999 & 0.018 & 10.1 & 10.4 & 0.03 & 0.999 & 0.100 & 297 & 297 \\
    $+0.684$ & 0.05 & 0.999 & 0.007 & 15.4 & 15.8 & 0.02 & 1.000 & 0.099 & 459 & 455 \\
    $+0.789$ & 0.01 & 1.000 & 0.003 & 26.0 & 26.9 & 0.01 & 1.000 & 0.083 & 617 & 605 \\
    $+0.895$ & $<$0.01 & 1.000 & $<$0.001 & 61.6 & 62.9 & 0.01 & 1.000 & 0.070 & 986 & 945 \\
    \rowcolor{orange!12}
    $+1.000$ & 0 & -- & -- & 213 & 215 & $<$0.01 & 1.000 & 0.025 & 1561 & 1027 \\
    \midrule
    Mean & -- & 0.999 & 0.092 & 8.3 & 8.5 & -- & 0.999 & 0.131 & 239 & 209 \\
    \bottomrule
  \end{tabular}
\end{table}

\subsection{Adaptive Volume Reconstruction}
Adaptive data representations~\cite{9264699,sicat2014sparse} enables scientific fields to be reconstructed at varying levels of spatial detail.
In addition to supporting value range queries,  our representation predicted block distributions provide a natural signal for allocating neural queries adaptively. 
Rather than evaluating the INR at every voxel, we use the entropy of the predicted block distribution to estimate value variation within a spatial block. 
A low-entropy distribution is concentrated over a narrow range of values, indicating that a coarse block-level estimate can represent the block reasonably well. 
In contrast, a high-entropy distribution is more dispersed and indicates greater variation within the block, where a single block-level estimate may be insufficient.
Based on this observation, we leverage our neural representation for an entropy-guided coarse-to-fine querying strategy for volume reconstruction for visualization.

We first query the predicted distribution for each block at a coarse scale and compute its entropy. 
We rank these blocks by entropy score, and high-entropy blocks are refined by querying the INR at individual voxel locations, whereas low-entropy blocks retain their coarse representation using the expected value of the predicted block distribution. 
This concentrates computational effort in regions with greater value variation while avoiding unnecessary point-wise evaluations in relatively homogeneous regions.
Table~\ref{tab:refinement} evaluates this adaptive querying strategy on the Hurricane and HCCI datasets and report the query reduction and reconstruction quality with PSNR score. 

For the Hurricane dataset, refining only the highest-entropy $5\%$ of $16^3$ blocks achieves a PSNR of $36.25$\,dB while reducing the number of neural queries by $17\times$, where the data reconstruction quality measurement metrics are plateaued. 
If the refinement ratio increases to $20\%$, the reconstruction quality is the same as the full voxel reconstruction in all four reconstruction quality metrics and achieves above $4.3\times$ query reduction and speedup.
Similarly, in the HCCI dataset, refining $5\%$ of the blocks achieves $53.43$\,dB with a $20\times$ query reduction, compared with $55.80$\,dB for exhaustive voxel-level reconstruction. 
With around $20\%$ block queries, compared with the ground truth, the block reconstruction is the same as the voxel-based query.
The results demonstrate that a small fraction of high-entropy regions accounts for most of the reconstruction detail required for high-quality visualization.

\begin{figure*}[t]
\centering   
\includegraphics[width=\linewidth]{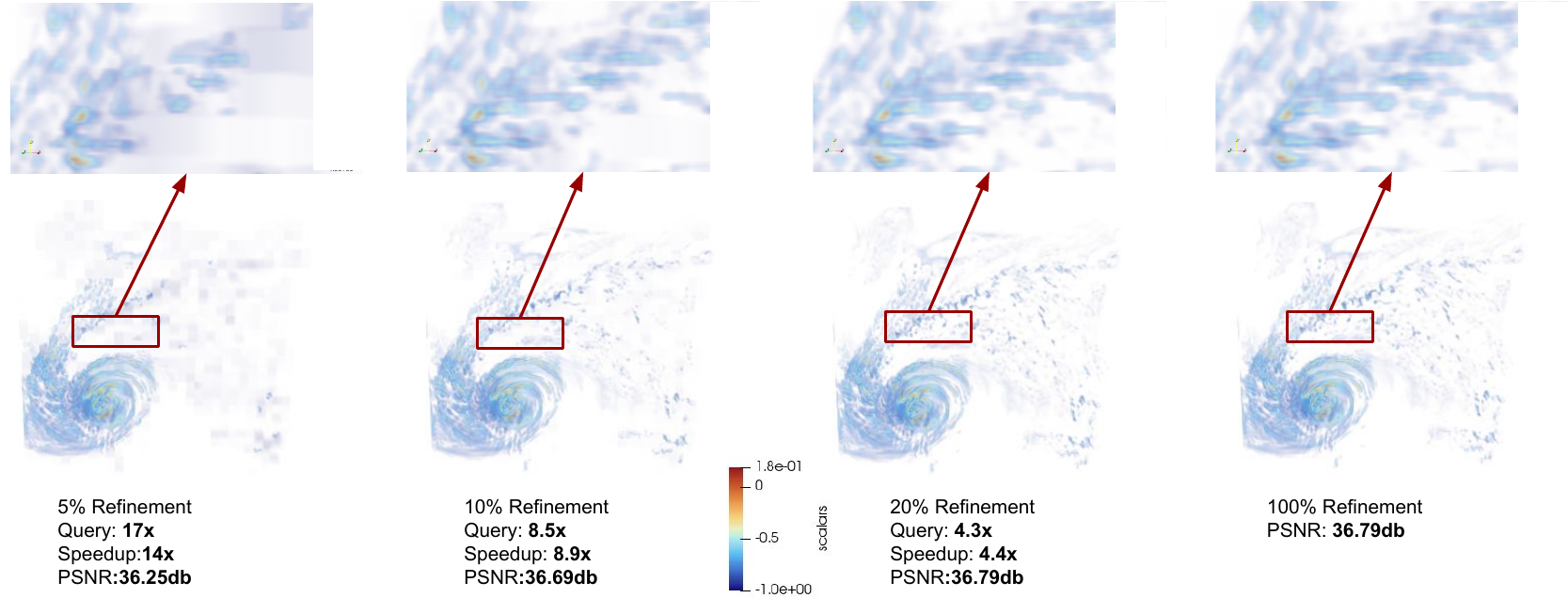}

\caption{Entropy-guided adaptive query for the hurricane data visualization. From left to right are the $5\%$, $10\%$, $20\%$ blocks, and full resolution. With $5\%$ block refine, some detail of the volume still blur and increase the refinement to $10\%$ and $20\%$ we can barely see the difference compared with the full volume reconstruction.}
\label{fig:hurricane_entropy}
\end{figure*}

For qualitative comparison, the query reduction can be further extended. Figure~\ref{fig:hurricane_entropy} shows qualitative comparisons of different percentages of block refinement. 
The entropy-guided queries preserve the major structures of the Hurricane fields while substantially reducing the number of neural network queries. 
In particular, the Hurricane example produces a visually similar reconstruction with a $10\times$ reduction in queries. 
Overall, entropy-guided adaptive querying turns the predicted distribution into a query-allocation mechanism: coarse distribution queries identify regions that can be represented inexpensively and regions that require finer evaluation. 
This enables the multi-scale INR to trade reconstruction quality for query cost without requiring exhaustive reconstruction of the volume.

\begin{table}[t]
  \centering
  \caption{Entropy-guided block refinement. Refinement is the fraction of $16^3$ blocks re-queried at voxel resolution; Query and Speedup are relative to querying every voxel.}
  \label{tab:refinement}
  \begin{tabular}{rrrrrrr}
    \toprule
    Re.(\%)t & PSNR & SSIM & MAE & Max. & Query & Speedup \\
    \midrule
    \multicolumn{7}{l}{\textit{Hurricane, $500 \times 500 \times 100$}} \\
      0\% & 33.63 & 0.9396 & 0.0113 & 1.984 & 3488$\times$ & 1257$\times$ \\
      1\% & 34.48 & 0.9465 & 0.0102 & 1.984 &   83$\times$ &   55$\times$ \\
      2\% & 35.14 & 0.9521 & 0.0094 & 1.984 &   42$\times$ &   41$\times$ \\
      3\% & 35.60 & 0.9561 & 0.0089 & 1.984 &   28$\times$ &   33$\times$ \\
      4\% & 35.99 & 0.9592 & 0.0085 & 1.984 &   21$\times$ &   21$\times$ \\
      5\% & 36.25 & 0.9612 & 0.0082 & 1.984 &   17$\times$ &   14$\times$ \\
      8\% & 36.60 & 0.9640 & 0.0079 & 1.984 &   11$\times$ &  9.2$\times$ \\
      \rowcolor{orange!12} 
     10\% & 36.69 & 0.9649 & 0.0078 & 1.984 &  8.5$\times$ &  8.9$\times$ \\
     15\% & 36.77 & 0.9658 & 0.0077 & 1.970 &  5.7$\times$ &  5.9$\times$ \\
     20\% & 36.79 & 0.9659 & 0.0077 & 1.962 &  4.3$\times$ &  4.4$\times$ \\
    100\% & 36.79 & 0.9659 & 0.0077 & 1.962 &    1$\times$ &    1$\times$ \\
    \midrule
    \multicolumn{7}{l}{\textit{HCCI, $560 \times 560 \times 560$}} \\
      0\% & 34.91 & 0.9788 & 0.0081 & 1.495 & 4096$\times$ & 1802$\times$ \\
      1\% & 40.10 & 0.9879 & 0.0056 & 1.495 &   98$\times$ &   43$\times$ \\
      2\% & 46.09 & 0.9948 & 0.0044 & 1.495 &   49$\times$ &   30$\times$ \\
      3\% & 50.59 & 0.9978 & 0.0039 & 1.091 &   33$\times$ &   20$\times$ \\
      4\% & 52.76 & 0.9988 & 0.0037 & 0.897 &   25$\times$ &   18$\times$ \\
      \rowcolor{orange!12}
      5\% & 53.43 & 0.9990 & 0.0035 & 0.883 &   20$\times$ &   14$\times$ \\
      8\% & 54.68 & 0.9995 & 0.0033 & 0.552 &   13$\times$ &  9.3$\times$ \\
     10\% & 55.29 & 0.9997 & 0.0032 & 0.284 &   10$\times$ &  8.1$\times$ \\ 
     15\% & 55.77 & 0.9999 & 0.0031 & 0.165 &  6.7$\times$ &  5.6$\times$ \\
     20\% & 55.90 & 0.9999 & 0.0031 & 0.165 &  5.0$\times$ &  3.9$\times$ \\
    100\% & 55.90 & 0.9999 & 0.0031 & 0.165 &    1$\times$ &    1$\times$ \\
    \bottomrule
  \end{tabular}
\end{table}

\subsection{Selective Reconstruction of Time-Varying Volumes}
The same query advantage extends to time-series volume reconstruction~\cite{wang2008importance}.
In time-varying data, a change in a block's value distribution signals when its reconstruction has become stale. 
At each timestep we compare the predicted distribution of every block with the distribution at the timestep when that block was last reconstructed. 
Blocks whose distribution has changed substantially are re-queried at voxel resolution; the remaining blocks keep their existing reconstruction. 

We use Wasserstein-1 distance~\cite{rubner2000emd} to measure the similar of block distribution, which quantifies the cost of transporting probability density between two distributions.
Formally, let $p_b^{\,t}$ be the predicted distribution of block $b$ at timestep $t$, and let $r_b$ be the timestep at which $b$ was last reconstructed. 
Block $b$ is re-queried when
\[
  W_1\!\left(p_b^{\,r_b},\,p_b^{\,t}\right) \geq \tau,
\]
where the threshold $\tau$ controls the refinement sensitivity.
We evaluate this on two datasets from The Well benchmark~\cite{ohana2024well}: \emph{Turbulent Radiative Mixing Layers--3D}
(TRL-3D), in which hot gas mixes turbulently with cold, dense gas
(101 timesteps on a $256\times128\times128$ grid), and \emph{Rayleigh--Taylor
Instability} (RT; 119 timesteps on a $128^3$ grid).

We compare the chained reconstruction against both the original ground-truth simulation and the full per-step voxel reconstruction.
Table~\ref{tab:tau_sweep} shows the expected trade-off: a smaller $\tau$ triggers more frequent updates, while a larger $\tau$ reduces the number of queries by tolerating greater distributional change. 
On TRL-3D with $\tau=0.02$, our method issues $4.30\times$ fewer queries than full per-step reconstruction (22.3\% of blocks updated per step) and reaches 40.14\,dB PSNR against the full
reconstruction, while the PSNR against ground truth drops only from 23.43\,dB to
23.34\,dB. 
RT shows the same trend: $\tau=0.01$ gives $2.41\times$ fewer queries at
40.61\,dB against the full reconstruction (29.83\,dB vs.\ 30.22\,dB against
ground truth), and $\tau=0.02$ gives $3.32\times$ fewer queries at 34.68\,dB.

\begin{figure*}[hbt!]
\centering   
\includegraphics[width=\linewidth]{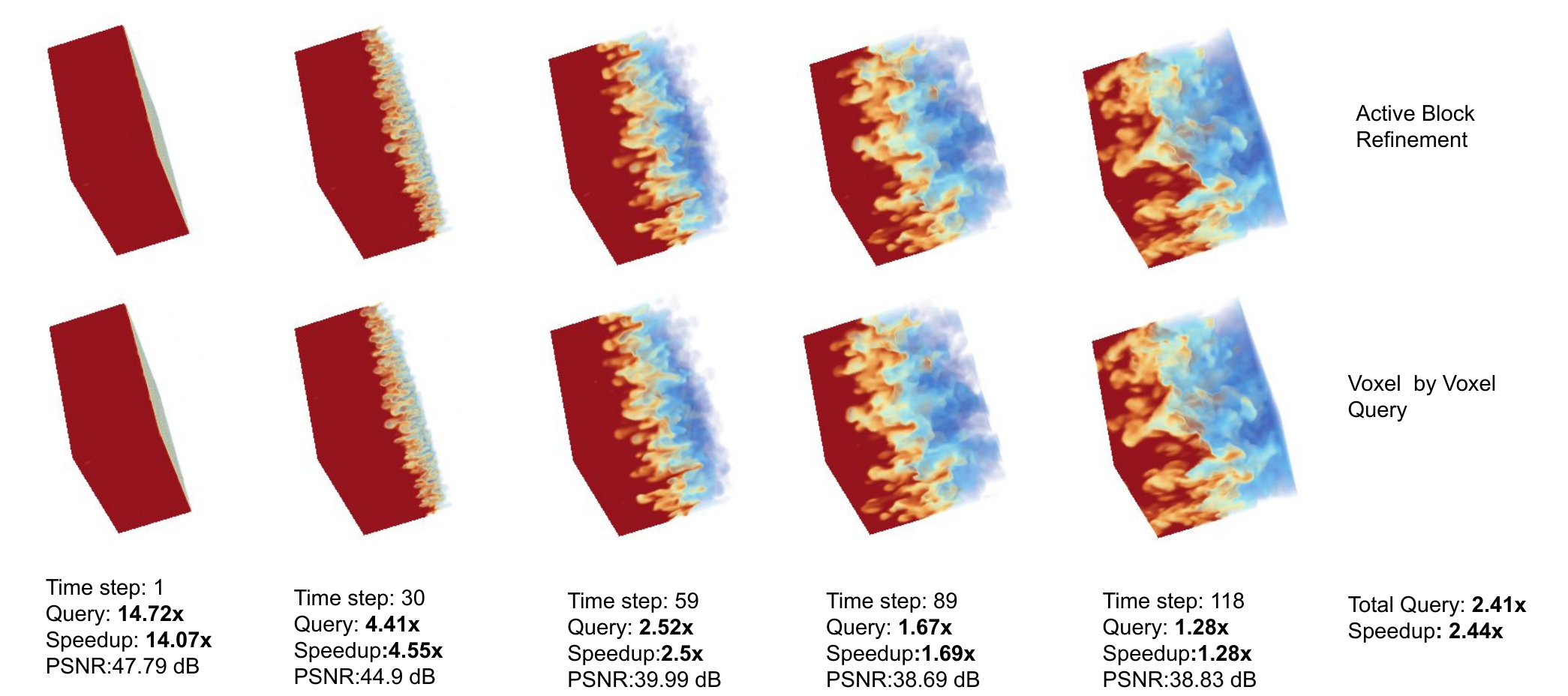}
\caption{The comparison of the time series visualization of the Rayleigh-Taylor instability–3D dataset with full voxel reconstruction compared with selected block update. top: volume reconstruction based on block distribution information. bottom: full voxel reconstruction. From left to right is time step 1, 30, 59, 89, 118.}
\label{fig:time_series_query}
\end{figure*}

The qualitative comparison in Fig.~\ref{fig:time_series_query} shows the that Rayleigh--Taylor Instability time series volume with $128^3$ in each time step. 
From the approach we can tell that  distribution-based refinement is visually indistinguishable from the full-resolution reconstruction. 
The top is the approach used the selected block refinement and the bottom is the voxel by voxel full volume reconstruction. 
From time 1, 30, 59, 89, and 118, we can tell that the overall query reduction range from 14.72x to 1.28x. If the data is sparse, then the query reduction is often increase, otherwise, it will be the opposite. 


\begin{table}[t]
  \centering
  \caption{Threshold sweep on TRL-3D (\texttt{Turbulent Radiative Mixing Layers - 3D},
  101 steps) and RT (\texttt{Rayleigh--Taylor Instability}, 119 steps), $8^3$ blocks.
  $\times$: query reduction vs.\ full per-step reconstruction.
  Upd: mean \% of blocks re-queried per step. PSNR (dB) vs.\ ground truth (GT)
  and vs.\ full reconstruction (Full).}
  \label{tab:tau_sweep}
  \resizebox{\columnwidth}{!}{%
  \setlength{\tabcolsep}{3pt}
  \begin{tabular}{lrrrrrrrr}
    \toprule
    & \multicolumn{4}{c}{TRL-3D} & \multicolumn{4}{c}{RT} \\
    \cmidrule(lr){2-5} \cmidrule(lr){6-9}
    $\tau$ & $\times$ & Upd(\%) & GT & Full & $\times$ & Upd(\%) & GT & Full \\
    \midrule
    0      & 1.00  & 100.0 & 23.43 & $\infty$ & 1.00  & 100.0 & 30.22 & $\infty$ \\
    0.0005 & 2.09  & 47.2  & 23.43 & 60.85    & 1.76  & 56.2  & 30.22 & 61.35 \\
    0.001  & 2.20  & 44.7  & 23.43 & 57.50    & 1.80  & 55.0  & 30.21 & 58.69 \\
    0.002  & 2.34  & 42.0  & 23.43 & 54.21    & 1.85  & 53.3  & 30.21 & 54.72 \\
    0.005  & 2.64  & 37.1  & 23.42 & 49.03    & 2.03  & 48.6  & 30.13 & 46.92 \\
    0.01   & 3.58  & 27.1  & 23.40 & 44.62    & \cellcolor{orange!12}2.41  & \cellcolor{orange!12}40.9  & \cellcolor{orange!12}29.83 & \cellcolor{orange!12}40.61 \\
    0.015  & 3.98  & 24.2  & 23.37 & 42.04    & 2.84  & 34.4  & 29.37 & 37.03 \\
    0.02   & \cellcolor{orange!12}4.30  & \cellcolor{orange!12}22.3  & \cellcolor{orange!12}23.34 & \cellcolor{orange!12}40.14    & 3.32  & 29.3  & 28.85 & 34.68 \\
    0.03   & 4.80  & 19.8  & 23.26 & 37.62    & 4.35  & 22.1  & 27.76 & 31.55 \\
    0.04   & 5.23  & 18.1  & 23.18 & 35.89    & 5.46  & 17.4  & 26.76 & 29.51 \\
    0.05   & 5.60  & 16.8  & 23.09 & 34.53    & 6.61  & 14.2  & 25.88 & 28.02 \\
    0.065  & 6.12  & 15.3  & 22.94 & 32.97    & 8.37  & 11.0  & 24.78 & 26.39 \\
    0.08   & 6.60  & 14.1  & 22.79 & 31.79    & 10.22 & 8.8   & 23.85 & 25.12 \\
    0.1    & 7.21  & 12.8  & 22.59 & 30.53    & 12.67 & 6.9   & 22.90 & 23.90 \\
    0.15   & 8.65  & 10.5  & 22.08 & 28.23    & 19.01 & 4.3   & 21.24 & 21.92 \\
    0.2    & 10.06 & 8.8   & 21.58 & 26.58    & 25.41 & 2.9   & 20.11 & 20.64 \\
    0.3    & 12.89 & 6.6   & 20.69 & 24.37    & 37.56 & 1.6   & 18.61 & 18.99 \\
    0.5    & 18.68 & 4.2   & 19.26 & 21.70    & 57.59 & 0.7   & 16.82 & 17.08 \\
    \bottomrule
  \end{tabular}}
\end{table}

\subsection{Distribution-Based Feature Tracking}
Distribution-based representations have been used to extract and track time-varying features~\cite{dutta2016tracking, dutta2017insitu} and local histograms are used as the search primitive of distribution-based feature search.

Here, we use the eye tracking of Hurricane Isabel~\cite{isabel2004} as an example of using the block distribution predicted by the INR for feature tracking. 
Hurricane eye tracking addresses a real scientific question: Where is the storm going?
In the north--south wind component $V$ of Hurricane Isabel, the storm appears as a dipole: a band of strong positive wind on one side of the eye, a band of strong negative wind on the other, and calm air in between.  
Since calm air ($V \approx 0$) is found throughout the domain, no value-based query can single out the eye.   
What sets it apart is that both wind bands meet around it.  
A local distribution captures this property, which makes the hurricane eye an interesting test for feature searching.

\begin{figure}[t]
\includegraphics[width=\linewidth]{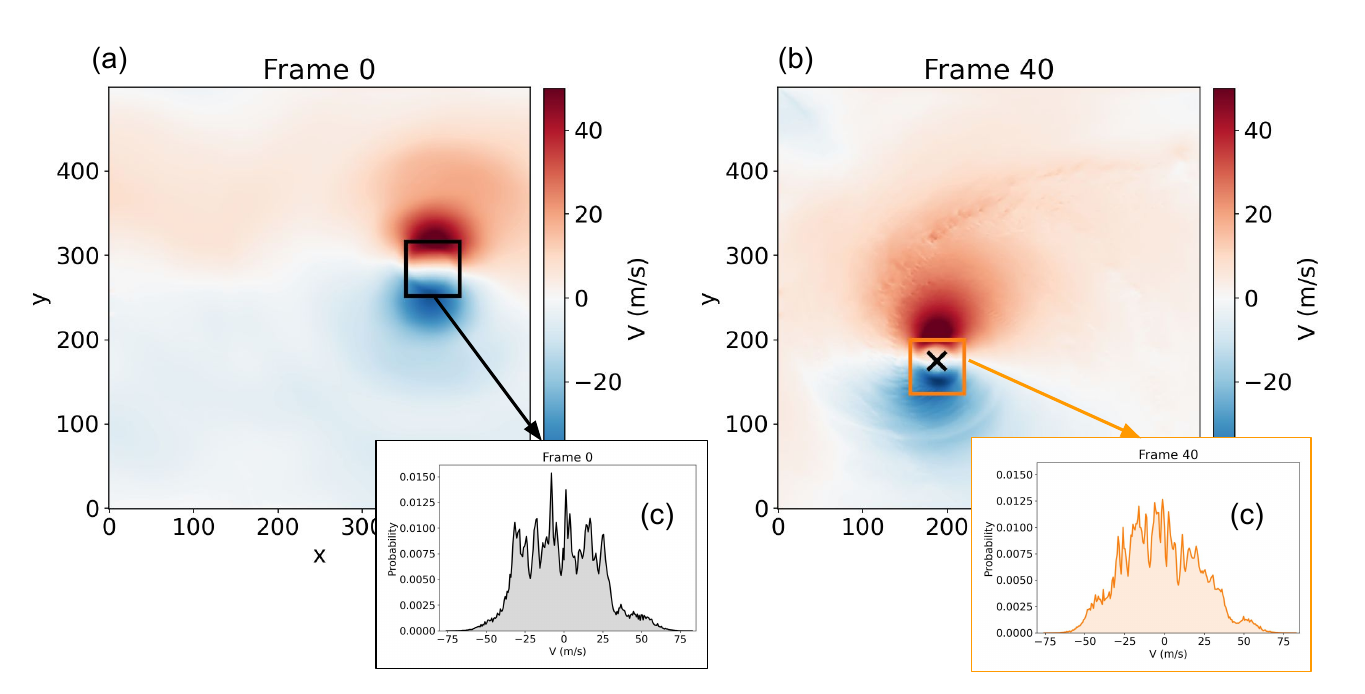}
\caption{Searching for the eye of Hurricane Isabel. (a)~The user selects a $64^3$ block at the eye; (b)~Searching all $64^3$ blocks of frame 40 with predicted distributions retrieves the eye, although the storm has traveled across the domain. (c)~The predicted distributions of the two blocks share the wide, two-tailed shape that characterizes the eye.}
\label{fig:hurricane}
\end{figure}

In this study, we select a $64^3$ block around the eye in the first time step.   
Our model predicts its distribution, which serves as a signature of the eye.  
As \autoref{fig:hurricane} (c) shows, this distribution is wide, with heavy tails on both sides, because the block holds strong positive wind, strong negative wind and the calm center at once.  
Blocks inside a single wind band have one-sided distributions, and blocks away from the storm have narrow ones around zero, so the signature is specific to the eye.  
To find the eye in another time step, we evaluate the model for every candidate $64^3$ block of that step and rank the blocks by the Wasserstein-1 distance~\cite{rubner2000emd} between their predicted distributions and the query.  
Each candidate costs a single network evaluation.
\autoref{fig:hurricane} (b) shows the result for frame 40. 
In the meantime, the eye has traveled around 200 voxels at time step 40, and the surrounding wind field has changed visibly.  
As shown in \autoref{fig:hurricane} (c), the predicted distributions of the selected and retrieved blocks exhibit similar bimodal characteristics.

Earlier distribution-based extraction and tracking methods~\cite{dutta2016tracking} rely on distributions precomputed on a fixed block grid.
A voxel-wise INR could perform the same search, but it would incur two computation costs. 
First, the voxel-wise INR must reconstruct every voxel covered by the candidate blocks. 
Second, since the INR returns only voxel values, a histogram must then be computed for each candidate block, adding substantial computation cost.
In both approaches, we search block histogram with stride 4, which ask for $110\times110\times10$ histogram distribution reconstruction using candidate blocks of size \(64^3\) placed across the \(500 \times 500 \times 100\) frame.
Our model predicts each block’s distribution directly, avoiding the need to reconstruct voxel values and compute histograms for every block. 
The process reduces the requirement of computation memory as the full volume is not reconstructed in our representation and the computation cost for histogram construction.
Our approach reduces the number of queries by up to \(207\times\) and  results in a $200\times$ speedup
in end-to-end feature search.

\subsection{Reconstruction Uncertainty Estimation}
In addition to block-level statistics, our representation also provide uncertainty quantification for individual voxel predictions during volume reconstruction.
At the finest scale, each block corresponds to a single voxel, and the model predicts a probability distribution rather than only a scalar value.
The expected value of this distribution provides the reconstructed scalar value, while its predicted distribution characterizes the uncertainty associated with the prediction. 
Previous work~\cite{li2026errorawaredistributionprediction} also use the non-parametric distribution prediction for uncertainty quantification. 
However, compared with previous work, the new method combines the block-wise distribution prediction with pixel-wise prediction.

Consequently, a single distribution prediction provides both reconstruction and uncertainty information without requiring multiple independently trained models or repeated stochastic inference.
We quantify this uncertainty using the spread of the predicted distribution.
For non-parametric modeling, we compute the variance directly from the predicted discrete distribution. 
Given the predicted probability $p_{i}$ associated with the i-th bin centered at $b_i$, the mean and variance are computed as in equation $\mathrm{Var}(y) = \sum_{i=1}^{n} p_i (b_i - \mu)^2, \mu = \sum_{i=1}^{n} p_i b_i$. 
A larger variance indicates that the predicted probability density is distributed across a wider range of values, whereas a smaller variance indicates that the distribution is concentrated around its mean. 
We evaluate the quality of this uncertainty estimate by examining the
relationship between predicted uncertainty and reconstruction error over Miranda $256\times256\times256$.
Voxels are ranked from low to high predicted uncertainty, and we progressively include voxels according to this ranking. 
For each fraction of included voxels, we compute the PSNR between the predicted and ground-truth values.
An informative uncertainty estimation should rank accurately reconstructed voxels ahead of less accurate ones; 

\begin{figure}[hbt!]
\centering   
\includegraphics[width=0.9\linewidth]{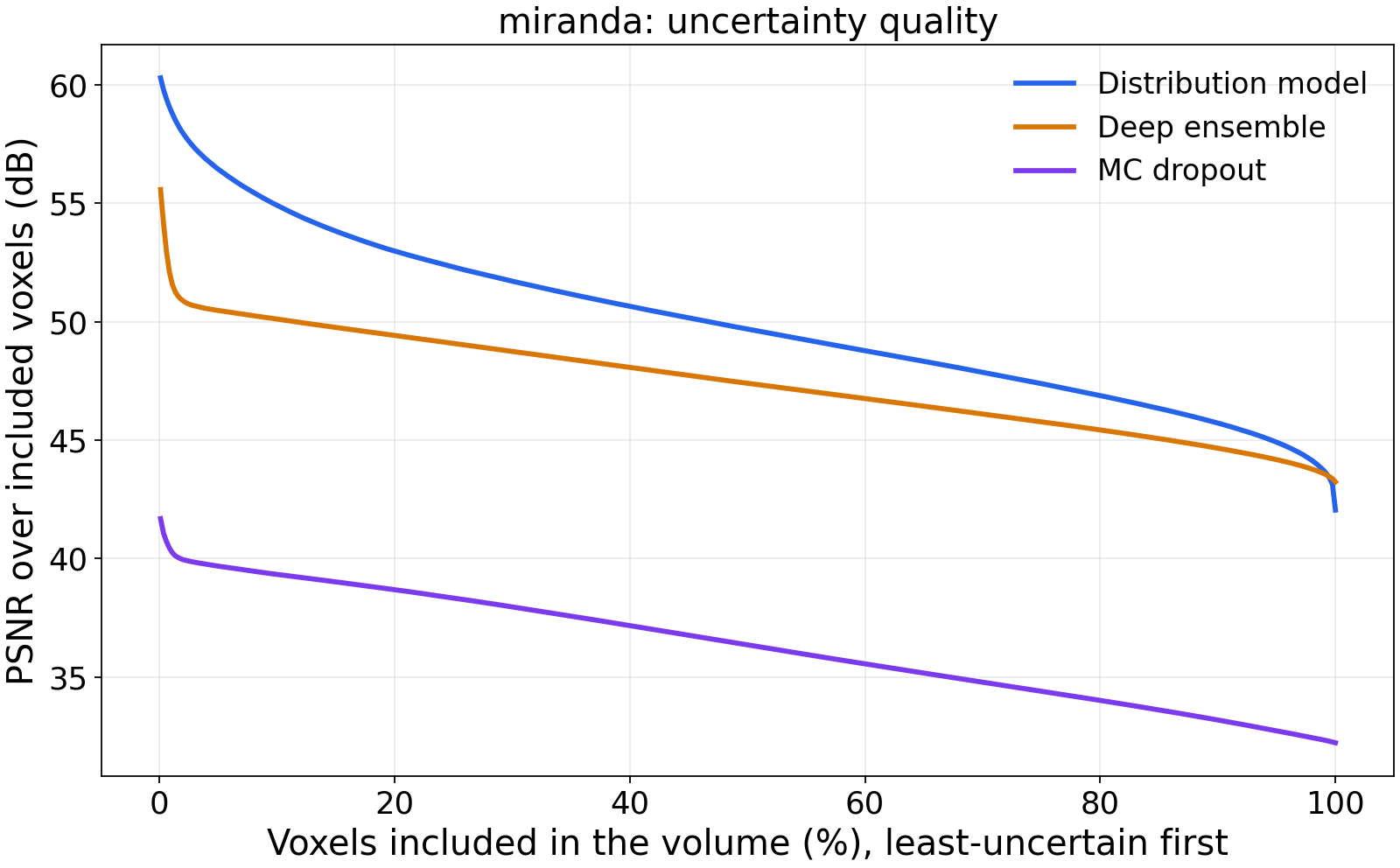}
\caption{Uncertainty quality on the Miranda dataset. The distribution model's curve stays above both baselines until the last few most-uncertain voxels, showing that its uncertainty best identifies where its errors are. The deep ensemble reaches a slightly higher full-volume PSNR but separates accurate from inaccurate voxels less well, and MC dropout lies well below both because dropout lowers its reconstruction quality.}
\label{fig:uq_comparison_foot}
\end{figure}

Figure~\ref{fig:uq_comparison_foot} compares the uncertainty quality of the distribution model against two standard baselines, a deep ensemble of 20 networks and MC dropout with 20 stochastic forward passes, on the Miranda dataset. 
All three methods share the same SIREN backbone and were trained for 10 epochs.
For each method, voxels are sorted by their predicted uncertainty and added from least to most uncertain, and the PSNR is computed over the voxels included so far. 
If uncertainty reliably indicates where a method is wrong, the most confident voxels should have the smallest errors, and the curve should stay high until the uncertain voxels are added. 
The distribution model's curve lies above both baselines across almost the entire range. It starts near 60 dB and declines gradually, dropping sharply only in the last $1\%$ of voxels. This shows that its largest errors are concentrated in the voxels it marks as most uncertain. 
The deep ensemble reaches a slightly higher full-volume PSNR (43.23 dB vs 42.04 dB), but its curve falls sharply within the first few percent of voxels and then stays 1–3 dB below the distribution model's, meaning its uncertainty separates accurate from inaccurate voxels less well.
MC dropout follows a similar shape but lies roughly 10 dB lower throughout, because dropout reduces its reconstruction quality. 

\section{Discussion and Conclusion}
In this work, we introduced a multi-scale distribution modeling framework for implicit neural representations of scientific volume data. 
In addition to point-wise reconstruction, our approach directly predicts value distributions over spatial blocks at different scales at arbitrary region. 
The predicted distributions enable efficient downstream analysis and visualization without exhaustively reconstructing the whole volume.
We demonstrate that the new representation is able to improve the computation efficiency in a range of applications. The proposed formulation can be generalized to major INR architectures, including SIREN, WIRE, ReLU with Fourier features, FINER, and Gauss.

Despite these advantages, the current work has several limitations. 
Constructing target histograms adds training overhead compared with learning simpler statistics, such as Gaussian parameters or minimum and maximum values. 
In addition, jointly modeling point-wise values and regional distributions can reduce point-wise reconstruction accuracy for some datasets, as shown in Table~\ref{tab:voxel-psnr}. 
The accuracy of predicted block distributions also varies with block size and spatial sampling density. Prediction errors may propagate to downstream applications, potentially leading to incorrect region pruning, insufficient refinement, or inaccurate feature matching.

Although the evaluated use cases demonstrate the versatility of the representation, further work is needed to optimize it for individual applications and compare it with methods designed specifically for those tasks.
At the end, histogram-based distributions support many scientific visualization and analysis tasks beyond those evaluated in this paper. Another direction is to apply our approach to INR volume rendering~\cite{Sahistan2026VizINR, Wu2024IVVHash, zavorotny2025cluster}, particularly to methods based on delta tracking.




\bibliographystyle{IEEEtran}
\bibliography{main.bib}

\end{document}